\pdfoutput=1
\PassOptionsToPackage{hyphens}{url}
\PassOptionsToPackage{numbers,sort&compress}{natbib}
\documentclass[onecolumn,colorlinks]{preprint}
\usepackage{placeins}

\usepackage{amsmath,amssymb,amsfonts}
\usepackage{bm}
\usepackage{booktabs}
\usepackage{multirow}
\usepackage{colortbl}
\usepackage{pifont}
\usepackage{xspace}

\newcommand{\cmark}{\textcolor{teal!80!black}{\ding{51}}}
\newcommand{\xmark}{\textcolor{red!75!black}{\ding{55}}}
\newcommand{\pmark}{\textcolor{orange!85!black}{\textbf{$\triangle$}}}

\newcommand{\paper}{DaCapo\xspace}

\titleformat{\paragraph}[runin]{\normalfont\bfseries}{}{0pt}{#1.}
\titlespacing*{\paragraph}{0pt}{0.45\baselineskip}{0.5em}

\usepackage[capitalize,noabbrev]{cleveref}

\definecolor{paperblue}{HTML}{1E3A5F}
\hypersetup{
  allcolors=paperblue,
  pdftitle={DaCapo: Unified Real-Time Character Replacement for Minute-Scale Videos},
  pdfauthor={Shengrong Gu, Peiyan Guan, Yequan Bie, Duo Li, Quande Liu, Xi Chen, Zili Yi}
}

\title{\paper: Unified Real-Time Character Replacement for Minute-Scale Videos}

\author{
  \normalsize\vspace{-0.5\baselineskip}
  {\normalfont\mdseries\small
   Shengrong Gu$^{1}$\hspace{1em}
   Peiyan Guan$^{2}$\hspace{1em}
   Yequan Bie$^{3}$\hspace{1em}
   Duo Li$^{1}$\hspace{1em}
   Quande Liu$^{2}$\hspace{1em}
   Xi Chen$^{2}$\hspace{1em}
   Zili Yi$^{1,\ast}$}\\
  \normalsize\vspace{-0.2\baselineskip}
  {\normalfont\mdseries\small
   $^{1}$Nanjing University\hspace{1.5em}
   $^{2}$Online Video BU, Tencent\hspace{1.5em}
   $^{3}$The Hong Kong University of Science and Technology}\\
  \normalsize\vspace{0.2\baselineskip}
  {\normalfont\mdseries\footnotesize
   $^{\ast}$Corresponding author: Zili Yi (\href{mailto:yi@nju.edu.cn}{\texttt{yi@nju.edu.cn}})}\\
  \normalsize\vspace{0.5\baselineskip}
  \href{https://github.com/Mahfaerac/DaCapo}{\raisebox{-0.2em}{\includegraphics[height=1.35em]{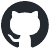}}}%
  \hspace{1.4em}%
  \href{https://huggingface.co/mahfaerac/DaCapo}{\raisebox{-0.2em}{\includegraphics[height=1.35em]{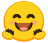}}}
}

\date{}

\begin{document}
\raggedbottom

\begin{abstract}
Video character replacement swaps people in a source video for reference identities while preserving motion, lighting, bystanders, and lip sync. Existing methods typically operate on short clips of 5--10~s and struggle to scale due to costly bidirectional attention, scarce paired long-video training data, and exposure bias in autoregressive generation. To address these challenges, we present DaCapo, an end-to-end, mask-free, and pose-free framework built around sparse anchoring and streaming synthesis, achieving minute-scale replacement from short-clip training. Within a single DiT adapted by one unified IC-LoRA, reference-guided anchoring establishes target identity anchors on keyframes, while source-guided temporal synthesis propagates the edit across successive video chunks conditioned on the anchor, the unmasked source stream, and its own history. Task-specific 3D RoPE layouts support this decoupled design, allowing target identity editing and background preservation to be coordinated without masks or pose skeletons. To bridge short-clip training and long-horizon inference, we combine reverse-paired real supervision, history corruption, and periodic anchor refresh to improve supervision quality and alleviate exposure bias. Finally, we pair four-step DMD with stage-aligned history conditioning and wavefront scheduling to emit one chunk per concurrent forward round after pipeline fill, reaching real-time 768p generation.
\end{abstract}

\maketitle

\begin{center}
\begin{minipage}{\linewidth}
\centering
\captionsetup{type=figure}
\includegraphics[width=0.98\linewidth]{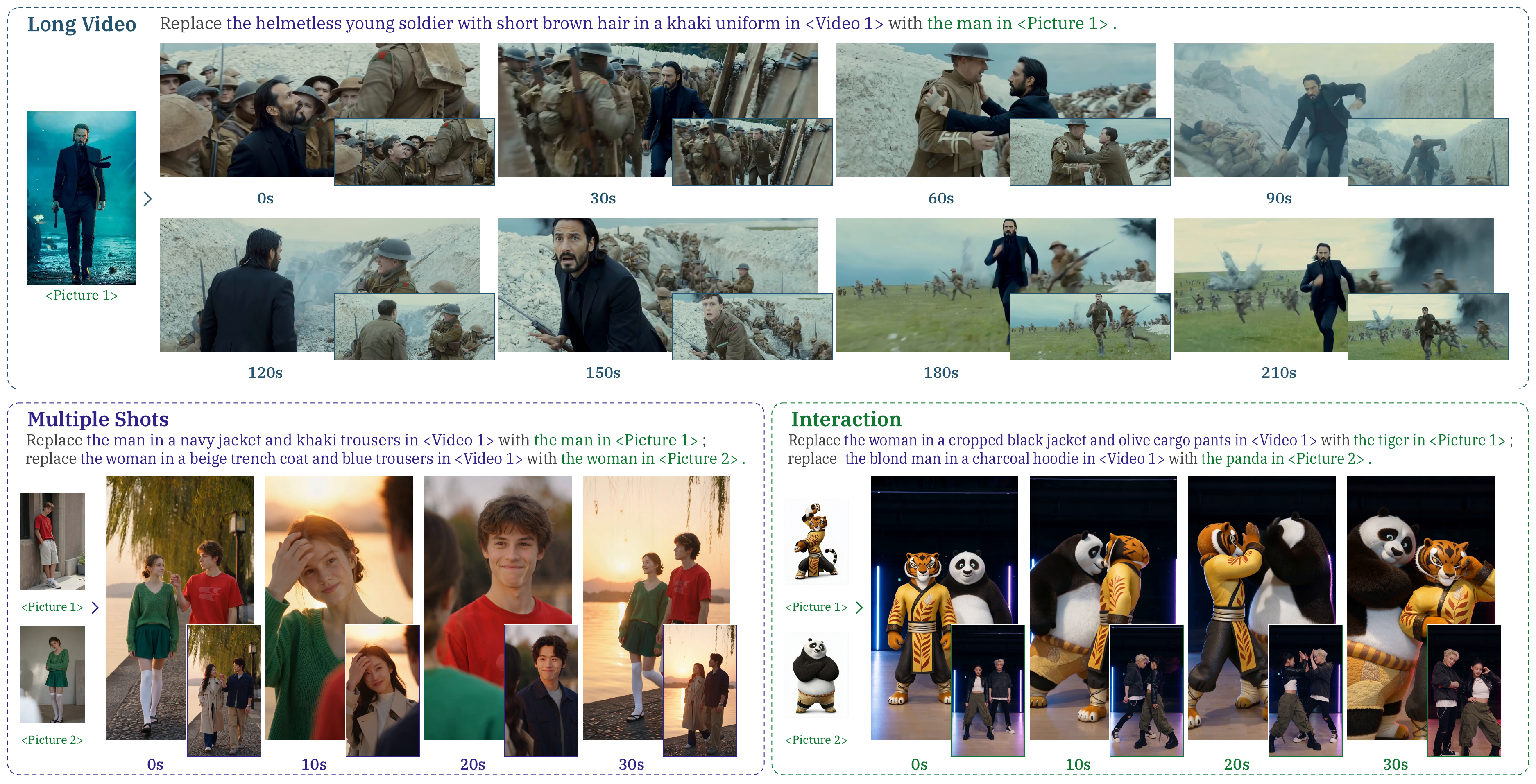}
\caption{\paper enables long-form video character replacement across diverse tasks.}
\label{fig:teaser}
\end{minipage}
\end{center}
\vspace{0.5\baselineskip}

\section{Introduction}
\label{sec:intro}

Video character replacement swaps one or more people in a source video for reference identities while the performance, camera motion, lighting, bystanders, and lip motion stay unchanged. A practical system must cover different visual styles (real humans, 2D anime, 3D characters), tolerate variations in body shape and style, sustain stable identity and appearance over minute-scale videos, and ideally keep pace with the input stream.

Current methods meet only part of these needs (\cref{tab:paradigm_comparison}).
Structure-guided inpainting pipelines (e.g., Wan-Animate~\cite{cheng2025wananimate}) cut out the person with per-frame masks and redraw the foreground from 2D poses and face crops. Targets with different proportions leave distorted limbs or dark mask borders.
In-context models (MoCha~\cite{xu2026mocha}, SCAIL-2~\cite{yan2026scail2}) drop the skeleton but still need masks to bind subjects, and place references, source, and target in one sequence, where every frame matches the identity against references from other views and attention cost grows quadratically with length. Both stay within short clips of $5\text{--}10\text{s}$.

Longer videos are generated chunk by chunk, each chunk conditioned on previously generated frames (the history). A model trained with clean history conditions on its own imperfect outputs at inference, accumulating drift, while training on long self-generated rollouts~\cite{yuan2026helios} is costly on a $20\text{B}+$ Diffusion Transformer (DiT)~\cite{peebles2023dit}. And since each chunk is denoised over several sequential steps before the next one starts, even few-step models stay below real time~\cite{jin2026waveforcing}.

Our key observation is that replacement contains two sub-problems of very different temporal density. Rendering a reference identity into the scene with the right view, proportion, and lighting is hard but needed only sparsely on keyframes to set the edit target. Once such a keyframe anchor is established, the continuous video can be synthesized autoregressively chunk by chunk from three complementary signals: the anchor provides target identity and appearance, the source stream provides motion, scene structure, and non-target content, and the history provides temporal context from prior chunks. We therefore propose \paper, a sparse anchoring and streaming synthesis framework built on a single DiT that executes reference-guided anchoring on sparse keyframes and source-guided temporal synthesis across chunks, periodically refreshing the anchor to supply updated identity constraints and curb cumulative reliance on prior history across long-video, multi-subject, and interactive scenarios (\cref{fig:teaser}). Our contributions are:
\begin{itemize}[leftmargin=*,nosep]
    \item A mask-free and pose-free sparse anchoring and streaming synthesis framework, where one In-Context Low-Rank Adaptation (IC-LoRA)~\cite{hu2022lora,huang2024iclora} module on one DiT is jointly trained for reference-guided anchoring and source-guided temporal synthesis, separated by non-overlapping 3D Rotary Position Embedding (RoPE)~\cite{su2024roformer} layouts.
    \item A short-train, long-infer paradigm combining reverse-paired real supervision (synthetic input, real target), history corruption, and detector-free periodic anchor refresh, alleviating exposure drift over minute-scale durations.
    \item A $4$-step trajectory-matched distillation scheme based on Improved Distribution Matching Distillation (DMD2)~\cite{yin2024dmd2} with wavefront scheduling~\cite{jin2026waveforcing}, advancing staggered chunks across GPUs to emit one completed chunk per concurrent forward round after pipeline fill and reaching real-time 768p streaming at $27.3$ frames per second (FPS) on $8\times\text{H100}$ GPUs.
\end{itemize}

\section{Related Work}
\label{sec:related}

\begin{table}[!htbp]
\centering
\small
\setlength{\tabcolsep}{6pt}
\renewcommand{\arraystretch}{1.15}
\begin{tabularx}{\linewidth}{@{}l*{6}{>{\centering\arraybackslash}X}@{}}
\toprule
Method & Pose-Free & Mask-Free & Multi-ID & Cross-Shape & Long-Term & Real-Time \\
\midrule
Wan-Animate~\cite{cheng2025wananimate} & \xmark & \xmark & \xmark & \pmark & \pmark & \xmark \\
MoCha~\cite{xu2026mocha} & \cmark & \pmark & \xmark & \pmark & \pmark & \xmark \\
SCAIL-2~\cite{yan2026scail2} & \cmark & \xmark & \cmark & \cmark & \pmark & \xmark \\
\midrule
\rowcolor{paperblue!10}
\paper (Ours) & \cmark & \cmark & \cmark & \cmark & \cmark & \cmark \\
\bottomrule
\end{tabularx}
\captionsetup{position=bottom}
\caption{Replacement paradigm comparison (Wan-Animate, SCAIL-2 in replacement mode). \cmark{} native, \pmark{} partial/conditional (MoCha uses a first-frame mask; Cross-Shape degrades on large shape gaps; baseline Long-Term relies on latent stitching), \xmark{} unsupported.}
\label{tab:paradigm_comparison}
\end{table}

\paragraph{Video Character Replacement}
Inpainting pipelines~\cite{jiang2025vace,hu2025hunyuancustom,hu2025animateanyone2,cheng2025wananimate} segment the source person~\cite{ravi2024sam2} and redraw the foreground from 2D poses, face crops, and relighting LoRAs~\cite{zhang2025iclight}.
In-context models remove skeletons yet keep masks, where MoCha~\cite{xu2026mocha} concatenates source video, first-frame mask, and references, while SCAIL-2~\cite{yan2026scail2} uses binding mask slots trained on reverse-driving pairs~\cite{yan2025scail}.
\paper unifies anchoring and synthesis in one IC-LoRA~\cite{huang2024iclora}, reading references only on sparse keyframes and passing latent anchors without masks or poses.

\paragraph{Short-Train, Long-Infer Autoregression}
Models trained on clean history drift at inference. Diffusion Forcing~\cite{chen2025diffusionforcing} trains with noisy context, and Helios~\cite{yuan2026helios} simulates drift on history during short-clip training to avoid rollout training. We bring drift simulation to replacement and add periodic anchor refresh for low-drift minute-scale synthesis.

\paragraph{Few-Step Distillation and Wavefront Streaming}
Step distillation~\cite{yin2024dmd2,meng2023distillation,song2023consistency} reduces denoising steps, and Wave Forcing~\cite{jin2026waveforcing} staggers consecutive chunks across replicas so each round emits one chunk, using an extra pass to refresh key/value caches. We pair $4$-step DMD2 with trajectory-matched history, exchanging only boundary latents across replicas.

\section{Method}
\label{sec:method}

Given a source video $\mathcal{V}^{\text{src}} = \{I_t^{\text{src}}\}_{t=1}^{T}$ with audio $\mathcal{A}^{\text{src}}$, a target subject description, and references $\mathcal{I}^{\text{ref}} = \{I_r^{\text{ref}}\}_{r=1}^{R}$, we generate a replaced video $\hat{\mathcal{V}} = \{\hat{I}_t\}_{t=1}^{T}$ that swaps the specified subjects while preserving bystanders, lighting, background, motion, and lip sync over minute-scale durations.

\begin{figure*}[!tbp]

\centering
\includegraphics[width=0.97\textwidth]{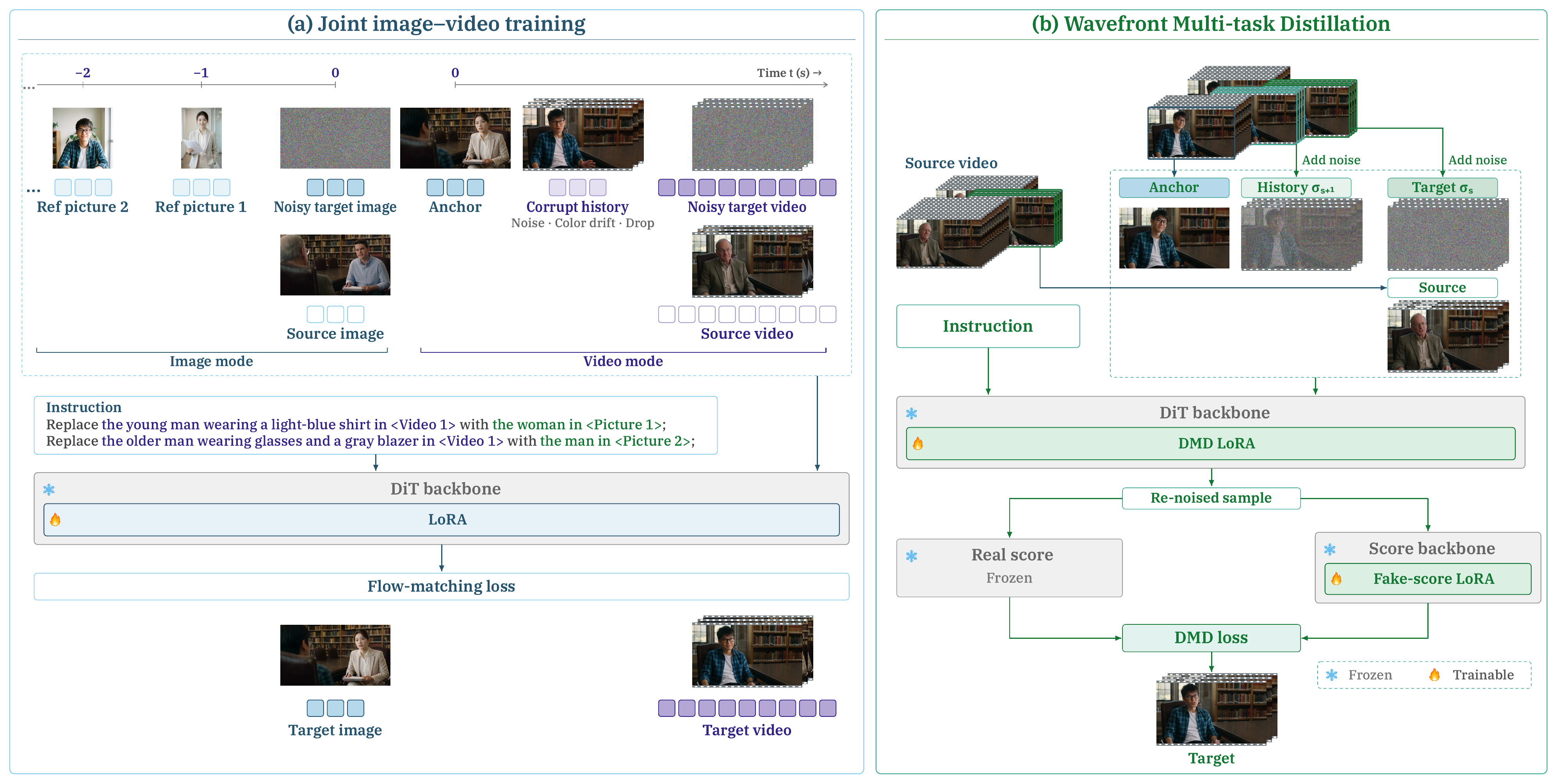}
\caption{Training and distillation pipeline of \paper. (a) Joint training of reference-guided anchoring (image mode) and source-guided temporal synthesis (video mode) on a shared DiT and unified IC-LoRA. (b) Wavefront multi-task distillation matching trajectory-aligned history across discrete noise steps.}
\label{fig:framework}
\end{figure*}

\subsection{Preliminaries}
\label{sec:prelim}
We build upon LTX-2.5~\cite{hacohen2026ltx2,lightricks2026ltx25}, a $22\text{B}$ audio-visual flow-matching Diffusion Transformer (DiT)~\cite{peebles2023dit,lipman2023flow,liu2023flow}.
A causal 3D Variational Autoencoder (VAE)~\cite{kingma2014vae,hacohen2024ltxvideo} maps an $F$-frame $H\times W$ clip to latents $\bm{z}_0 \in \mathbb{R}^{f \times h \times w \times c}$, with $f = 1 + (F-1)/8$, $h = H/32$, $w = W/32$, and $c = 128$ ($h\cdot w$ tokens per latent frame; e.g., $48$ frames at $1376\times 768$ yield $f=6, h=24, w=43$).
Under rectified flow~\cite{liu2023flow}, a linear path connects $\bm{z}_0$ and $\bm{\epsilon} \sim \mathcal{N}(\bm{0}, \bm{I})$ over $\sigma \in [0, 1]$:
\begin{equation}
    \bm{z}_\sigma = (1 - \sigma)\bm{z}_0 + \sigma\bm{\epsilon}, \quad \bm{v}^* = \bm{\epsilon} - \bm{z}_0,
    \label{eq:rectified_flow}
\end{equation}
where $\bm{v}_\Theta(\bm{z}_\sigma, \sigma, \mathcal{C})$ predicts $\bm{v}^*$ conditioned on clean context $\mathcal{C}$ and source audio $\mathcal{A}^{\text{src}}$ via cross-attention. In base training and multi-step inference, context tokens in $\mathcal{C}$ take timestep $0$ (overridden only for intermediate history latents during wavefront distillation in \cref{sec:distill}).

\subsection{Sparse Anchoring, Streaming Synthesis}
\label{sec:dual_branch}

\begin{figure}[!htbp]
\centering
\includegraphics[width=0.78\linewidth]{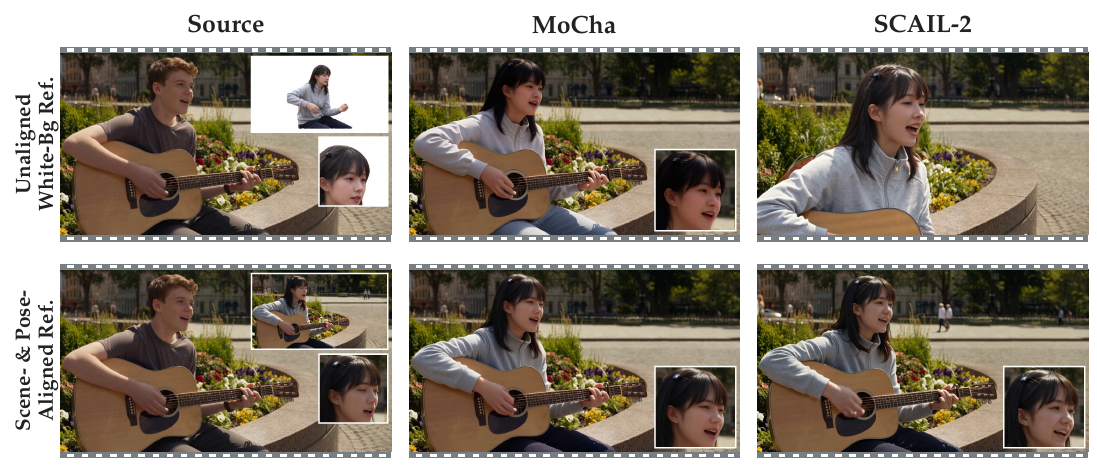}
\caption{Reference preparation sensitivity, comparing an unaligned white-background reference (top) against a scene- and pose-aligned reference (bottom).}
\label{fig:ref_sensitivity}
\end{figure}

\paragraph{Task Factorization Within One Model}
Character replacement involves two sub-problems of distinct temporal density, namely (i) sparse keyframe anchoring that renders reference identities under source viewpoints, proportions, lighting, and styles, and (ii) chunk-wise video synthesis combining that anchor with source motion and prior frames. In-context models~\cite{xu2026mocha,yan2026scail2} solve both jointly, making every frame attend to references across views and degrading when reference pose or background differs from the source (\cref{fig:ref_sensitivity}).
Chaining an external image editor decouples both stages but requires a second backbone and stalls streaming for keyframe decoding and re-encoding. As measured at $1024\text{px}$ in \cref{tab:keyframe_latency} under a common timing boundary (from given source keyframe, references, and prompt until the video model's anchor latent is ready), standalone editors~\cite{qwen2026image21,bfl2026flux3klein,wu2025qwenimage} suffer rising latency across $1\text{--}3$ references plus text-encoding and pixel-space VAE overhead. Sharing the video VAE latent space, LTX-2.5 IC-LoRA outputs anchor latents directly without pixel decoding or re-encoding, keeping anchoring latency low enough to sustain real-time streaming once the wavefront fills.

\begin{table}[!htbp]
\centering
\small
\setlength{\tabcolsep}{6pt}
\renewcommand{\arraystretch}{1.15}
\begin{tabularx}{\linewidth}{@{}l*{3}{>{\centering\arraybackslash}X}@{}}
\toprule
Method & 1 Ref (DiT / Total) & 2 Refs (DiT / Total) & 3 Refs (DiT / Total) \\
\midrule
Qwen-Image-Edit~\cite{wu2025qwenimage} & 3.31s / 3.59s & 4.99s / 5.33s & 6.96s / 7.37s \\
FLUX.3 klein~\cite{bfl2026flux3klein} & 1.51s / 1.84s & 2.19s / 2.60s & 2.94s / 3.43s \\
Qwen-Image-2.1 Turbo~\cite{qwen2026image21} & 1.03s / 1.37s & 1.26s / 1.69s & 1.50s / 2.03s \\
\midrule
\rowcolor{paperblue!10}
LTX-2.5 IC-LoRA (Ours) & \textbf{0.72s / 0.86s} & \textbf{0.98s / 1.13s} & \textbf{1.23s / 1.40s} \\
\bottomrule
\end{tabularx}
\captionsetup{position=bottom}
\caption{Keyframe editing latency ($1024\text{px}$) across $1\text{--}3$ references, timed from given inputs until the video anchor latent is ready (DiT / Total, where Total adds text encoding and pixel-space VAE encode/decode). LTX-2.5 IC-LoRA shares the video latent space without pixel-space VAE overhead.}
\label{tab:keyframe_latency}
\end{table}

\paper executes both tasks inside one DiT adapted by one unified IC-LoRA $\Delta\Theta$ (\cref{fig:framework}a), taking neither poses nor masks since targets are text-specified. Because both tasks share the video VAE latent space without pixel-space decoding or re-encoding, anchoring outputs a denoised anchor latent $\hat{\bm{z}}^{\text{anc}}$ that synthesis uses directly as its anchor condition $\bm{z}^{\text{anc},(k)} = \hat{\bm{z}}^{\text{anc}}$. As shown in \cref{tab:keyframe_latency}, this shared latent design reduces $1024\text{px}$ anchoring latency to $0.86\text{s}$ / $1.13\text{s}$ / $1.40\text{s}$ across $1\text{--}3$ references, avoiding the $2.03\text{s}\text{--}7.37\text{s}$ overhead of standalone editors.

\paragraph{Reference-Guided Anchoring}
Anchoring denoises $\bm{z}_\sigma^{\text{anc}}$ toward clean $\bm{z}^{\text{anc}}$ from source keyframe latent $\bm{z}^{\text{src}}$ and $R$ references via
\begin{equation}
\bm{X}_{\text{anc}} = \left[\bm{z}_{\sigma}^{\text{anc}};\; \bm{z}^{\text{src}};\; \bm{z}_1^{\text{ref}} + \bm{e}_1^{\text{slot}},\; \dots,\; \bm{z}_R^{\text{ref}} + \bm{e}_R^{\text{slot}}\right],
\label{eq:x_anc}
\end{equation}
where $\bm{e}_r^{\text{slot}}$ are learnable slot embeddings distinguishing characters or views. Condition and target tokens never conflict within a denoising pass. Letting $\mathcal{T}(\cdot)$ denote the token set of a latent tensor, each token $\bm{x}$ takes coordinate $(\tau, y, x)$ (in seconds and pixels at the latent interval's midpoint, normalized to $(20\text{s}, 2048, 2048)$) under the anchoring 3D RoPE layout $\mathcal{R}_{\text{anc}}(\bm{x})$ (\cref{fig:framework}a):
{\small
\begin{equation}
    \mathcal{R}_{\text{anc}}(\bm{x}) = 
    \begin{cases}
        (0,\; y,\; x), & \bm{x} \in \mathcal{T}(\bm{z}_{\sigma}^{\text{anc}}), \\
        (0,\; y,\; x + \Delta_W), & \bm{x} \in \mathcal{T}(\bm{z}^{\text{src}}), \\
        (-r,\; y,\; x), & \bm{x} \in \mathcal{T}(\bm{z}_r^{\text{ref}}),\; r \in [1,R].
    \end{cases}
    \label{eq:rope_img}
\end{equation}
}%
Shifting $\bm{z}^{\text{src}}$ solely along width by $\Delta_W \ge W$ keeps source and target horizontal intervals disjoint while aligning rows for lighting and background transfer; negative steps $-r$ isolate references. For selective multi-subject replacement without corrupting bystanders or hallucinating occluded parts (e.g., faces on back views), a VLM generates visibility-aware prompts describing only attributes visible in the current camera view while leaving bystander descriptions intact.

\paragraph{Source-Guided Temporal Synthesis}
Given anchor $\bm{z}^{\text{anc},(k)}$ ($\hat{\bm{z}}^{\text{anc}}$ at inference, clean $\bm{z}^{\text{anc}}$ in training), synthesis generates chunk $\bm{z}_{\sigma}^{(k)} \in \mathbb{R}^{n \times h \times w \times c}$ conditioned on clean audio and three inputs concatenated as
\begin{equation}
\bm{X}_{\text{syn}}^{(k)} = \left[\bm{z}_{\sigma}^{(k)};\; \bm{z}^{\text{anc},(k)};\; \bm{z}^{\text{hist},(k)};\; \bm{z}^{\text{src},(k)}\right],
\label{eq:x_syn}
\end{equation}
combining (1) anchor $\bm{z}^{\text{anc},(k)}$ for target identity, (2) history $\bm{z}^{\text{hist},(k)} \in \mathbb{R}^{f_h \times h \times w \times c}$ ($f_h = 3$, covering $24$ frames or $1\text{s}$ prior) for temporal continuity, and (3) source chunk $\bm{z}^{\text{src},(k)}$ for motion and unedited regions. Separating these three roles ensures the source drives local motion and unedited regions while the anchor supplies target identity and history maintains short-range smoothness. Tokens attend bidirectionally inside each window and autoregress across chunks through $\bm{z}^{\text{hist},(k)}$, organized under each chunk's local temporal origin via $\mathcal{R}_{\text{syn}}(\bm{x})$ (\cref{fig:framework}a):
{\small
\begin{equation}
    \mathcal{R}_{\text{syn}}(\bm{x}) = 
    \begin{cases}
        (0,\; y,\; x), & \bm{x} \in \mathcal{T}(\bm{z}^{\text{anc},(k)}), \\
        (\tau,\; y,\; x), & \bm{x} \in \mathcal{T}(\bm{z}^{\text{hist},(k)}) \cup \mathcal{T}(\bm{z}_{\sigma}^{(k)}), \\
        (\tau,\; y,\; x + \Delta_W), & \bm{x} \in \mathcal{T}(\bm{z}^{\text{src},(k)}).
    \end{cases}
    \label{eq:rope_vid}
\end{equation}
}%
Each chunk places its anchor in $\tau \in [0, 1/24)\text{s}$, leaves a gap $\Delta_{\text{gap}} = 80/24\text{s}$ before placing $f_h = 3$ history latents ($f_h = 0$ for $k=0$) and target $\bm{z}_{\sigma}^{(k)}$, and shifts $\bm{z}^{\text{src},(k)}$ by $\Delta_W \ge W$ in time alignment with $\tau$. Without this spatial offset, co-located source and target tokens cause the model to confuse source and reference features.

\begin{figure*}[!tbp]

\centering
\includegraphics[width=0.97\textwidth]{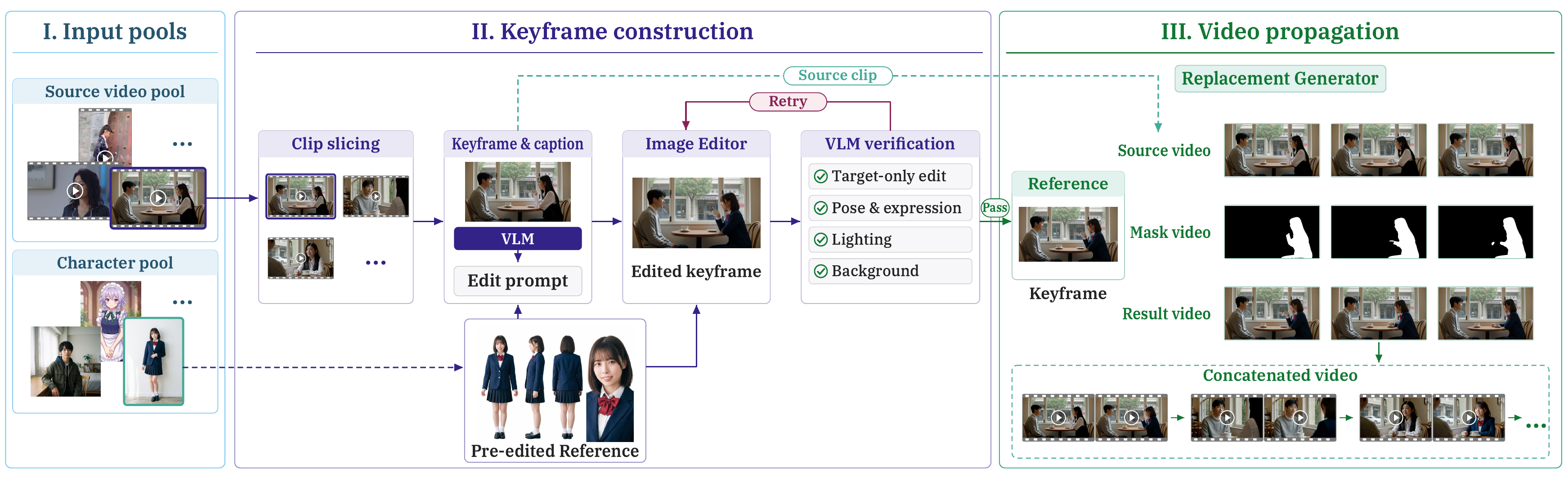}
\caption{Reverse-paired data construction pipeline: (I) source clip slicing and identity sampling, (II) reference pre-editing, VLM prompting, keyframe replacement, and four-check filtering with retries, and (III) mask-guided propagation via SCAIL-2~\cite{yan2026scail2} and MoCha~\cite{xu2026mocha} ($\le 121$ frames, concatenated per source video). Training reverses the pair so real footage is the target, mitigating synthetic artifacts.}
\label{fig:data_pipeline}
\end{figure*}

\paragraph{Unified Joint IC-LoRA Training}
One unified IC-LoRA $\Delta\Theta$ (rank $256$, attaching shared linear adapters across spatial-temporal self-attention, text/audio cross-attention, and feed-forward layers plus a small anchoring-only slot-embedding MLP) is trained jointly from scratch on the frozen DiT (\cref{fig:framework}a), sampling anchoring and synthesis batches at $1\!:\!3$. Both tasks share the same rectified-flow matching objective, with noisy inputs and target velocities defined in \cref{eq:rectified_flow}. Because the synthesis anchor reuses the anchoring output at $(0, y, x)$ while the other condition groups do not overlap and $\bm{e}_r^{\text{slot}}$ activates only on references (stripped during synthesis), one parameterization serves both tasks and allows joint $4$-step distillation (mixed with text-to-video and image-to-video) without separate distillation runs under our compute budget.

\subsection{Short-Train, Long-Infer Autoregression}
\label{sec:short_long}

Training on minute-long videos or multi-chunk self-rollouts~\cite{yuan2026helios} is costly on a $22\text{B}$ backbone. We train solely on clips up to $5\text{s}$ and generalize to fixed $2\text{s}$ chunks at minute scale via three designs.

\paragraph{Reverse-Paired Data Construction}
To supervise outputs strictly with real footage, we synthesize replaced source videos in reverse (\cref{fig:data_pipeline}), yielding $30\text{k}$ video pairs ($40$ hours) and $10\text{k}$ multi-reference image groups. First, a VLM selects primary subject $A$ on the initial keyframe (reversing clips whose face appears only at the end), pre-edits a sampled identity $B$'s references into unified sheets, and prompts an image editor to replace $A$ with $B$ until passing four checks (ArcFace identity distance $< 0.24$, YOLOX-L box $\text{IoU} \ge 0.3$, pose/expression consistency, and VLM bystander preservation audit). Second, SeC-4B video segmentation and tracking supply target masks to SCAIL-2~\cite{yan2026scail2} and MoCha~\cite{xu2026mocha}, which propagate edits across $\le 121$-frame clips; clips from the same source are concatenated and truncated whenever the target disappears for $3$ consecutive frames. Training swaps input and target so the synthetic clip ($B$) is $\mathcal{V}^{\text{src}}$ and the real clip ($A$) is $\mathcal{V}^{\text{gt}}$ (providing targets, clean anchors, and history frames). This keeps synthetic drift and texture artifacts on the input side, mitigating the model from learning upstream synthetic artifacts as targets.

\paragraph{History Corruption}
At inference, the model conditions on its own imperfect history, accumulating drift. Following training-time perturbation~\cite{yuan2026helios}, we corrupt the $f_h = 3$ ground-truth history latents ($24$ frames, $1\text{s}$) with color drift and per-latent noise to mimic low-frequency color shifts and high-frequency distortion:
\begin{equation}
\tilde{\bm{z}}^{\text{hist}} = (1 - \sigma_h)\,\mathcal{E}_{\text{VAE}}\!\left(\mathcal{P}_{\text{color}}(\bm{I}^{\text{hist}})\right) + \sigma_h\bm{\epsilon},
\label{eq:hist_corrupt}
\end{equation}
where $\bm{\epsilon}\sim\mathcal{N}(\bm{0},\bm{I})$, $\mathcal{P}_{\text{color}}$ applies random color drift with $50\%$ probability (Lab shifts, saturation, exposure, and optional Gaussian blur under constant and linear-ramp schedules; details in Appendix~\ref{sec:supp_arch}), and $\sigma_h\sim\mathcal{U}(0,\sigma_{\max})$ with $\sigma_{\max}=1/3$. On continuation samples, we drop the entire history with $15\%$ probability (retaining only the anchor), keep clean history with $10\%$ probability, and inject per-latent noise on the remaining $75\%$ (none at inference). During joint fine-tuning, corrupted history retains conditioning timestep $0$ so the model tolerates errors under the clean-context rule. Chunk lengths vary dynamically around $2\text{s}$ with resolution-homogeneous batching during training (covering $f_h=0$ and $f_h>0$) and stay fixed at $2\text{s}$ at inference.

\paragraph{Periodic Anchor Refresh}
Conditioning solely on the initial anchor amplifies drift under turns, occlusions, or subject re-appearance. At the start of each fixed $2\text{s}$ chunk, lightweight rules (abrupt frame changes, dissimilarity to the current anchor, or exceeding a duration limit) and the VLM (checking target visibility from the instruction) jointly decide whether to refresh the anchor or reuse the previous one. When the target leaves the frame, the VLM pauses refresh and keeps the previous anchor in buffer while synthesis follows the source background. When refreshed, reference-guided anchoring runs asynchronously on the chunk's starting keyframe while synthesis retains the prior history $\bm{z}^{\text{hist}}$, restoring identity upon re-entry without dedicated shot-cut models or trackers. Moreover, prepending a duplicate first frame to each chunk and discarding its decoded output (pseudo first frame) removes the causal VAE's $t=0$ single-frame boundary artifact.

\begin{figure*}[!tbp]

\centering
\includegraphics[width=0.97\textwidth]{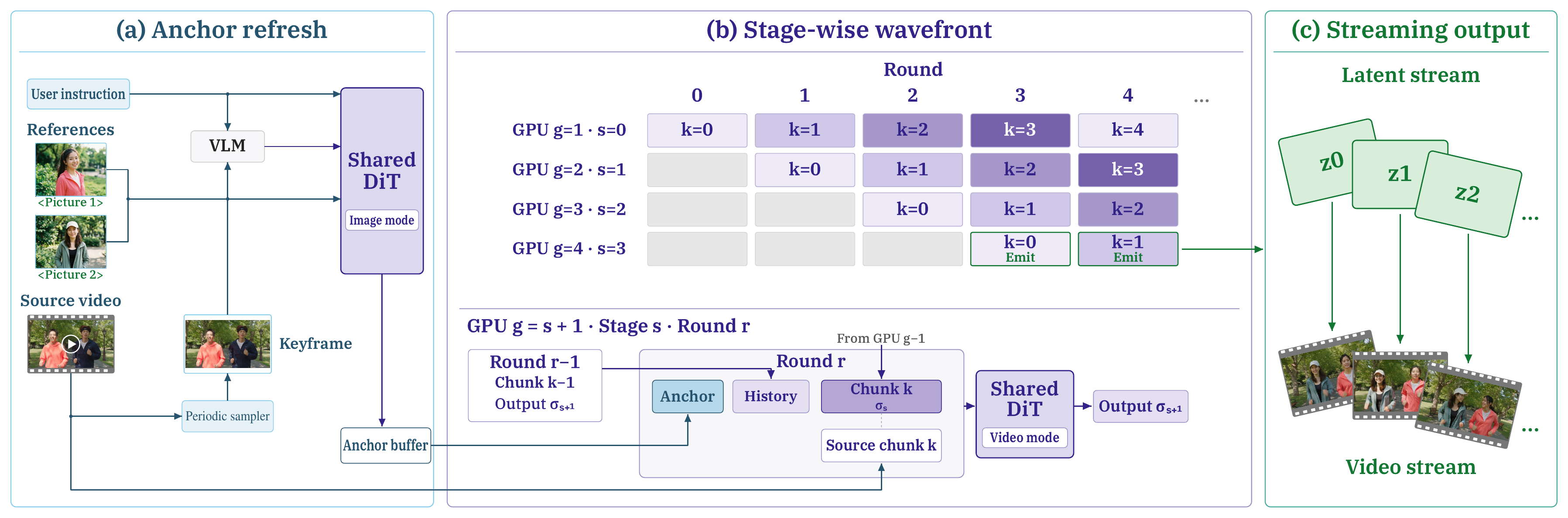}
\caption{End-to-end streaming pipeline: (a) asynchronous VLM prompting and periodic anchoring per $2\text{s}$ chunk, (b) $4$-GPU stage-wise wavefront emitting one completed chunk per round after fill, and (c) continuous streaming VAE decoding.}
\label{fig:inference_pipeline}
\end{figure*}

\subsection{Wavefront Distillation \& Streaming}
\label{sec:distill}

\paragraph{Trajectory-Matched $4$-Step Distillation}
Sequential sampling waits for all $S$ denoising steps of a chunk before starting the next, requiring $S$ forward rounds per chunk~\cite{jin2026waveforcing}. We eliminate this wait via discrete wavefront distillation (\cref{fig:framework}b), training an outer $4$-step DMD2~\cite{yin2024dmd2} LoRA merged with the unified LoRA under CFG-free schedule $\sigma_0 > \sigma_1 > \sigma_2 > \sigma_3 > \sigma_4 = 0$ ($S=4$). Mixing image, video, text-to-video, and image-to-video data, target noise is drawn from $\{\sigma_0,\ldots,\sigma_{S-1}\}$, while stage $s$ of chunk $k \ge 1$ overrides the clean-history timestep-$0$ rule by conditioning on its predecessor's tail at the next cleaner level $\sigma_{s+1}$:
\begin{equation}
\bm{z}^{\text{hist},(k)}_s = \operatorname{Tail}_{f_h}\!\left(\bm{z}_{\sigma_{s+1}}^{(k-1)}\right),\qquad 0\le s<S,
\label{eq:traj_hist}
\end{equation}
explicitly setting the history conditioning timestep to $\sigma_{s+1}$ (anchor and source remain at $0$). For video distillation, target and history are sliced from the same encoded video; training noises ground-truth history via \cref{eq:rectified_flow}, while inference directly uses chunk $k-1$'s output tail after step $s$, keeping history cleaner than the target at every stage and reaching clean history ($\sigma_S=0$) at the final step.

\paragraph{Wavefront Pipeline Scheduling}
Adapting Wave Forcing~\cite{jin2026waveforcing}, we bind stages $s \in \{0,\ldots,S-1\}$ ($\sigma_s \to \sigma_{s+1}$) to fixed GPUs $g = s+1$ (\cref{fig:inference_pipeline}b). With chunk $k \ge 0$ and round $r \ge 0$, chunk $k$ runs stage $s$ in round $r = k + s$, giving active wavefront
\begin{equation}
\mathcal{F}_r=\left\{\bm{z}_{\sigma_s}^{(r-s)}\;\middle|\;0\le s<S,\;r-s\ge0\right\}.
\label{eq:wavefront}
\end{equation}
Each GPU $g = s+1$ processes chunk $k = r-s$ using the $f_h$ boundary tail ($\sim 1\text{ MB}$) retained locally from its previous round's chunk $k-1$, passing denoised chunk latents to the next GPU. Unlike Wave Forcing, which needs $S+1$ replicas for an extra KV-cache refresh pass~\cite{jin2026waveforcing}, \paper uses local bidirectional attention with no KV-cache refresh, so four replicas run the full wavefront and emit one $2\text{s}$ chunk per round after pipeline fill, matching sequential single-GPU execution with $0.0$ maximum element-wise latent difference.
Our deployment uses $8$ H100 GPUs, assigning $4$ GPUs to DiT wavefront stages, $1$ GPU to vLLM-served Gemma-4-31B-it, $1$ GPU to $4$-step reference-guided anchoring, $1$ GPU to text encoding, and $1$ GPU to the streaming VAE codec, with the VLM, anchoring, text encoding, and VAE stages running asynchronously alongside the DiT wavefront. After a $4$-round pipeline warmup, one $2\text{s}$ ($48$-frame) chunk completes every $1.76\text{s}$, sustaining $27.3$ FPS end-to-end and $34.2$ FPS DiT throughput on minute-scale 768p videos.

\section{Experiments}
\label{sec:experiments}

\begin{figure*}[!tbp]

\centering
\includegraphics[width=\textwidth]{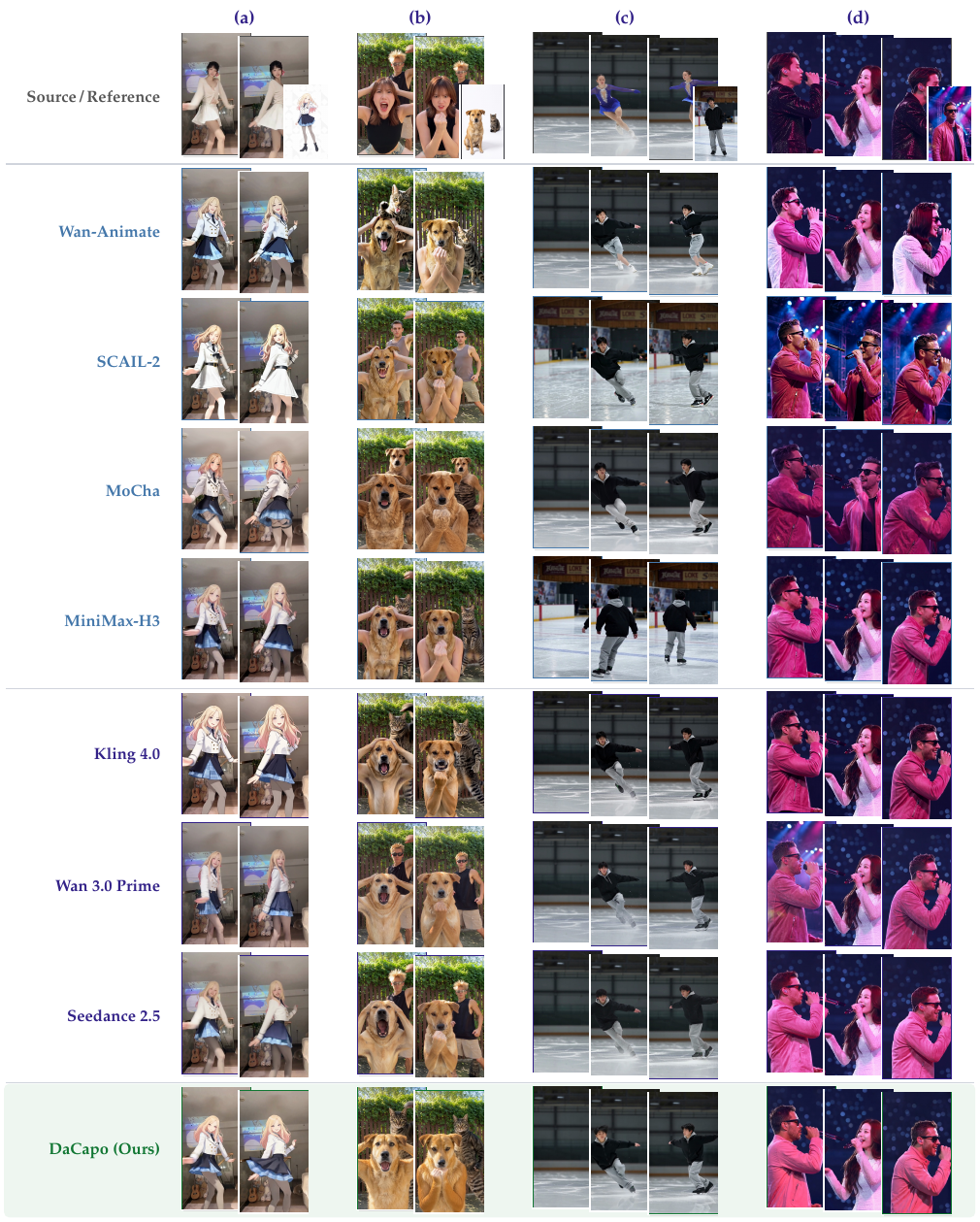}
\caption{Qualitative comparisons across four $5\text{s}$ cases covering cross-style motion, multi-subject replacement, subject entry, and shot transitions. By decoupling reference-guided anchoring from temporal synthesis, \paper uses complex-background, varied-pose references to preserve source motion, scenes, and bystanders, achieving competitive short-clip quality alongside leading proprietary models while supporting long streaming. Chronological frames use blue, purple, and green borders for open-source, proprietary, and our outputs.}
\label{fig:qual_main}
\end{figure*}

\subsection{Experimental Setup}
\label{sec:exp_setup}

\paragraph{Implementation Details}
We build upon the LTX-2.5 $22\text{B}$ dev FP8-Quanto backbone and train with DDP across $8$ H100 GPUs. Freezing the backbone and audio branch, we train rank-$256$ LoRA adapters on video self-attention, text and audio-to-video cross-attention, and video feed-forward layers over $10\text{k}$ multi-reference image groups and $30\text{k}$ reverse-paired videos ($40$ hours) with dynamic window slicing. Joint fine-tuning runs $5\text{k}$ steps (AdamW, learning rate $10^{-4}$, shifted logit-norm timestep sampling, per-GPU video batch size $1$ with $3$ gradient accumulation steps, image batch size $2$ every $4$ steps, video history corrupted via \cref{eq:hist_corrupt}). Wavefront distillation runs $10\text{k}$ steps mixing task and teacher-generated T2V/I2V data at $1\!:\!1$, updating the fake-score LoRA and full-parameter discriminator $4$ times per generator step (all AdamW at $5\times 10^{-6}$, schedule $\{1.0,\,0.9375,\,0.8333,\,0.625,\,0\}$, history at $\sigma_{s+1}$ via \cref{eq:traj_hist}, generator adversarial weight $0.03$; full hyperparameters in Appendix~\ref{sec:supp_arch}). Streaming inference merges both LoRAs in BF16 and runs on $8$ H100 GPUs over fixed $2\text{s}$ chunks with periodic anchor refresh ($4$ DiT, $1$ Gemma-4-31B-it via vLLM, $1$ anchoring, $1$ text encoder, $1$ VAE codec) and clean source audio ($\sigma=0$).

\paragraph{Baselines, Benchmarks, and Metrics}
We compare against open-source replacement models Wan-Animate~\cite{cheng2025wananimate} and SCAIL-2~\cite{yan2026scail2} (replacement mode), MoCha~\cite{xu2026mocha}, MiniMax-H3~\cite{minimax2026h3}, and commercial models Seedance 2.5, Kling 4.0, and Wan 3.0 Prime. For the main comparison, baselines use full CFG-enabled sampling. Open-source models extend generation through overlapping continuation with clean history latents, while proprietary models continue across segments using the preceding segment's final frame. For the efficiency comparison, we additionally evaluate few-step variants using LightX2V~\cite{lightx2v} LoRAs.
Paired evaluation uses minute-long BEDLAM2.0~\cite{tesch2025bedlam2} sequences with matched motion, camera trajectories, scenes, and lighting across swapped characters. The rendered scenes and identities are strictly disjoint from our real-world training corpus. We evaluate full-frame reconstruction with PSNR, SSIM~\cite{wang2004ssim}, and LPIPS~\cite{zhang2018lpips}, and target identity with Subject DINO~\cite{oquab2023dinov2} on SAM3-localized character crops~\cite{carion2025sam3}. Temporal-window evaluation measures how quality changes during a rollout; full metric and frame-alignment settings are provided in Appendix~\ref{sec:supp_runtime}. Real-world evaluation further covers the replacement scenarios in \cref{fig:qual_main}, long-horizon ablations, and streaming throughput.

\begin{table*}[!tbp]

\centering

\footnotesize
\setlength{\tabcolsep}{4pt}
\begin{adjustbox}{max width=\linewidth}
\begin{tabular}{lcccccccccccc}
\toprule
\multirow{2}{*}{Method} & \multicolumn{3}{c}{PSNR$\uparrow$} & \multicolumn{3}{c}{SSIM$\uparrow$} & \multicolumn{3}{c}{LPIPS$\downarrow$} & \multicolumn{3}{c}{Subject DINO$\uparrow$} \\
\cmidrule(lr){2-4} \cmidrule(lr){5-7} \cmidrule(lr){8-10} \cmidrule(lr){11-13}
 & $0\text{--}20\text{s}$ & $20\text{--}40\text{s}$ & $40\text{--}60\text{s}$ & $0\text{--}20\text{s}$ & $20\text{--}40\text{s}$ & $40\text{--}60\text{s}$ & $0\text{--}20\text{s}$ & $20\text{--}40\text{s}$ & $40\text{--}60\text{s}$ & $0\text{--}20\text{s}$ & $20\text{--}40\text{s}$ & $40\text{--}60\text{s}$ \\
\midrule
Seedance 2.5 & 20.09 & 20.13 & 19.20 & 0.7328 & 0.6778 & 0.6691 & 0.1862 & 0.2158 & 0.2129 & 0.8865 & 0.8862 & 0.8905 \\
Kling 4.0 & 17.72 & 17.40 & 17.55 & 0.6469 & 0.6544 & 0.6504 & 0.2423 & 0.2683 & 0.2633 & 0.8344 & 0.8694 & 0.8622 \\
Wan 3.0 Prime & 19.42 & 19.68 & 19.94 & 0.6975 & 0.6550 & 0.6616 & 0.2237 & 0.2575 & 0.2617 & 0.8894 & \textbf{0.8981} & \textbf{0.9150} \\
\midrule
MiniMax-H3~\cite{minimax2026h3} & 17.06 & 16.84 & 17.48 & 0.6314 & 0.6206 & 0.6370 & 0.2862 & 0.3046 & 0.2977 & 0.8037 & 0.7936 & 0.8206 \\
Wan-Animate~\cite{cheng2025wananimate} & 19.28 & 17.07 & 17.43 & 0.7935 & 0.7670 & 0.7827 & \underline{0.1494} & 0.1844 & 0.1776 & 0.8455 & 0.7790 & 0.7458 \\
SCAIL-2~\cite{yan2026scail2} & 19.38 & 17.18 & 17.89 & 0.7922 & 0.7717 & 0.7413 & \textbf{0.1469} & 0.1787 & 0.1771 & 0.8430 & 0.7840 & 0.7643 \\
MoCha~\cite{xu2026mocha} & \underline{21.24} & \underline{20.50} & \underline{20.83} & \textbf{0.8199} & \textbf{0.8069} & \underline{0.7979} & 0.1583 & \textbf{0.1572} & \underline{0.1696} & \textbf{0.8989} & 0.8770 & 0.8857 \\
\midrule
\rowcolor{paperblue!10}
\paper (Ours) & \textbf{21.89} & \textbf{21.57} & \textbf{21.72} & \underline{0.8022} & \underline{0.8005} & \textbf{0.8016} & 0.1607 & \underline{0.1693} & \textbf{0.1602} & \underline{0.8988} & \underline{0.8960} & \underline{0.8949} \\
\bottomrule
\end{tabular}
\end{adjustbox}
\captionsetup{position=bottom}
\caption{Quantitative comparisons on $20$ paired $60\text{s}$ BEDLAM2.0~\cite{tesch2025bedlam2} videos across three $20\text{s}$ windows (CFG-enabled multi-step baselines). Bold and underlined denote best and second-best per column.}
\label{tab:main_quant}
\end{table*}

\subsection{Comparison with State-of-the-Art Methods}
\label{sec:sota_comparison}

\paragraph{Quantitative and Qualitative Results}
In \cref{tab:main_quant}, \paper achieves the highest PSNR across all temporal windows and maintains competitive structural, perceptual, and identity fidelity throughout minute-long videos. Wan-Animate and SCAIL-2 lose reconstruction quality and subject similarity as rollouts grow longer, whereas \paper remains more consistent. Proprietary models retain strong target identity but exhibit greater background drift across continued segments, while MoCha offers strong early reconstruction quality at substantially lower throughput. These results support separating sparse reference-guided anchoring from source-guided temporal synthesis for long-form replacement.
\cref{fig:qual_main} compares cross-style anime dancing, selective multi-subject replacement with untouched bystanders, subject entry on an ice rink, and rapid concert shot transitions. Across these scenarios, \paper preserves source choreography, scene lighting, and background content while recovering target identity upon re-entry and maintaining temporal continuity.

\begin{table*}[!tbp]

\centering

\small
\setlength{\tabcolsep}{4pt}
\begin{adjustbox}{max width=\linewidth}
\begin{tabular}{llccccc}
\toprule
Method & Setting & GPUs & Steps & Native FPS & Time / $5\text{s}$ & Throughput (FPS) \\
\midrule
Wan-Animate & Standard / $4$-Step & $8$ & $20\;/\;4$ & 16 & $78.2\text{s}\;/\;25.8\text{s}$ & $1.02\;/\;3.10$ \\
SCAIL-2 & Standard / $4$-Step & $8$ & $40\;/\;4$ & 16 & $211.9\text{s}\;/\;19.0\text{s}$ & $0.38\;/\;4.21$ \\
MoCha & Standard / $4$-Step & $8$ & $50\;/\;4$ & 16 & $558.3\text{s}\;/\;43.6\text{s}$ & $0.14\;/\;1.83$ \\
MiniMax-H3 & Standard / $4$-Step & $8$ & $50\;/\;4$ & 24 & $145.9\text{s}\;/\;27.6\text{s}$ & $0.82\;/\;4.35$ \\
\midrule
\rowcolor{paperblue!10}
\paper & $4$-Step Wavefront & $8$ & $4$ & 24 & $4.4\text{s}$ & $27.3$ \\
\bottomrule
\end{tabular}
\end{adjustbox}
\captionsetup{position=bottom}
\caption{768p efficiency comparison (FlashAttention-3). Baselines run $8$-GPU Ulysses parallelism over $5\text{s}$ clips ($80$ frames at $16$ FPS or $120$ at $24$ FPS) with pre-encoded conditions ($4$-step uses LightX2V~\cite{lightx2v}). \paper runs $8$-GPU streaming; Time / $5\text{s}$ ($4.4\text{s}$) is converted from steady-state throughput ($27.3$ FPS) over $120$ frames.}
\label{tab:efficiency}
\end{table*}

\paragraph{Streaming Throughput}
\cref{tab:efficiency} compares 768p inference efficiency aligned over $5\text{s}$ segments ($80$ or $120$ frames). Even with $8$ GPUs and pre-encoded conditions, LightX2V $4$-step baselines achieve only $1.83\text{--}4.35$ FPS ($6.3\text{--}14.9\times$ slower than \paper) and standard baselines drop below $1.1$ FPS, because Ulysses sequence parallelism incurs all-to-all communication across GPUs at every denoising step and executes each clip sequentially. Overlapping denoising chunks via the $8$-GPU streaming deployment keeps every DiT replica active on a distinct chunk while exchanging only $\sim 1\text{ MB}$ boundary tails, achieving real-time $27.3$ FPS streaming at $24$ FPS native output while periodic anchor refresh and history propagation sustain minute-scale generation without restarting sampling per chunk.

\subsection{Ablation Studies}
\label{sec:ablation}

\paragraph{Ten-Minute Long-Horizon Ablation}
We ablate history corruption, periodic anchor refresh, and history propagation across three $10$-minute continuous sequences partitioned into ten $1$-minute evaluation windows (\cref{tab:ablation}). Subject DINO follows the main setup. Background PSNR and SSIM are computed against source frames exclusively outside the $41\text{ px}$-dilated SAM3~\cite{carion2025sam3} GT character mask (evaluating the full frame whenever no GT character is present). Lip sync uses SyncNet~\cite{chung2016syncnet} (\texttt{syncnet\_python} on the longest continuous face track with muxed source audio, averaging Sync-C and Sync-D over non-silent, valid-confidence windows; frame strips and per-minute curves in Appendix~\ref{sec:supp_long_ablation}).
To measure chunk-boundary changes over actual $2\text{s}$ chunk seams $\mathcal{B}$ recorded in the streaming schedule, we decode generated and source frames to \texttt{uint8} floats in $[0, 255]$ at half resolution, compute pixel- and channel-averaged RGB differences $d_G(i), d_S(i)$ between frames $i-1$ and $i$ over $\mathcal{B}$, and define
\begin{equation}
E_{\mathrm{seam}}=\operatorname{median}_{i\in\mathcal{B}}
\left|\frac{d_G(i)}{d_S(i)+10^{-3}}-1\right|.
\label{eq:seam_error}
\end{equation}
Here $10^{-3}$ on $[0, 255]$ avoids division by zero, and the median limits spikes on nearly static frames. The three test sequences have no shot cuts (for cut-containing videos, seams coinciding with source cuts should be excluded). Note that $E_{\mathrm{seam}}$ quantifies boundary magnitude deviation relative to source motion rather than visual smoothness alone, and should be interpreted alongside visual inspection.

\begin{table}[!htbp]
\centering
\footnotesize
\setlength{\tabcolsep}{4pt}
\renewcommand{\arraystretch}{1.15}
\begin{tabularx}{\linewidth}{@{}l*{4}{>{\centering\arraybackslash}X}@{}}
\toprule
Metric & Full Method & w/o Anchor Refresh & w/o History Corruption & w/o History Propagation \\
\midrule
Subject DINO$\uparrow$ & 0.6046 & 0.6079 & 0.5076 & 0.6021 \\
Bg PSNR$\uparrow$ & 34.26 & 28.66 & 24.62 & 34.38 \\
Bg SSIM$\uparrow$ & 0.9734 & 0.9675 & 0.9371 & 0.9735 \\
Sync-C$\uparrow$ & 5.757 & 5.939 & 5.168 & 5.471 \\
Sync-D$\downarrow$ & 8.055 & 7.940 & 8.391 & 8.317 \\
Seam Error$\downarrow$ & 1.796 & 1.643 & 2.205 & 6.987 \\
\bottomrule
\end{tabularx}
\captionsetup{position=bottom}
\caption{Ten-minute ablation across three sequences (mean over valid minutes; Seam Error is the median across measured seams).}
\label{tab:ablation}
\end{table}

\paragraph{Result Analysis}
\cref{tab:ablation} highlights clear trade-offs rather than one variant winning every metric. Note that real-world $10$-minute Subject DINO ($0.6046$) is lower than on controlled $60\text{s}$ BEDLAM2.0 clips ($0.8949$) because unedited $10$-minute footage includes frequent profile turns, partial occlusions, small distant subjects, and strong lighting shifts. Dropping history corruption causes severe color and appearance drift ($0.5076$ DINO, $24.62\text{ dB}$ Bg PSNR). Retaining only the initial anchor avoids periodic re-anchoring perturbations and slightly improves DINO, Sync, and Seam Error, yet lacks scene grounding and degrades background fidelity ($34.26 \to 28.66\text{ dB}$). Removing history propagation keeps per-frame backgrounds intact ($34.38\text{ dB}$) but spikes Seam Error ($1.796 \to 6.987$), because each $2\text{s}$ chunk re-samples high-frequency textures and micro-lighting independently without prior boundary context, causing visible boundary flicker. The full model trades the extra compute of periodic refresh for balanced identity, background, and temporal continuity, alleviating long-horizon drift.

\section{Conclusion}
\label{sec:conclusion}

We presented \paper, a unified mask-free and pose-free framework for video character replacement. By integrating reference-guided anchoring and source-guided temporal synthesis within one DiT and IC-LoRA via non-overlapping 3D RoPE layouts and direct latent handover, \paper preserves source motion and scenes while delivering high-fidelity replacement. Reverse-paired real supervision, history corruption, and periodic anchor refresh generalize short-clip training to minute-scale generation, while $4$-step trajectory-matched distillation and wavefront scheduling achieve real-time 768p streaming ($27.3$ FPS) on eight H100 GPUs. Across $60\text{s}$ paired evaluations and $10$-minute continuous streams, \paper outperforms open-source and commercial baselines in reconstruction fidelity while maintaining competitive subject identity at $6.3\text{--}14.9\times$ higher throughput than $4$-step alternatives.

\paragraph{Limitations and Future Work}
Limited by the LTX high-compression VAE, low-resolution inputs and fast-motion regions may still show local blurriness, and since \paper is mask-free and relies on user text descriptions, it may confuse subjects of similar appearance in multi-person scenes. In future work, we aim to address these issues.

\FloatBarrier
{\small
\setlength{\bibsep}{1.5pt}
\bibliographystyle{ieeenat_fullname}
\bibliography{main}

@String(CVPR  = {CVPR})

@String(ICCV  = {ICCV})

@String(NIPS  = {NeurIPS})

@String(ACCV  = {ACCV})

@String(ICLR  = {ICLR})

@inproceedings{xu2026mocha,
  title     = {{MoCha}: End-to-End Video Character Replacement without Structural Guidance},
  author    = {Zhengbo Xu and Jie Ma and Ziheng Wang and Zhan Peng and Jun Liang and Jing Li},
  booktitle = CVPR,
  year      = {2026}
}

@article{cheng2025wananimate,
  title   = {{Wan-Animate}: Unified Character Animation and Replacement with Holistic Replication},
  author  = {Gang Cheng and Xin Gao and Li Hu and Siqi Hu and Mingyang Huang and Chaonan Ji and Ju Li and Dechao Meng and Jinwei Qi and Penchong Qiao and others},
  journal = {arXiv preprint arXiv:2509.14055},
  year    = {2025}
}

@article{yan2025scail,
  title   = {{SCAIL}: Towards Studio-Grade Character Animation via In-Context Learning of {3D}-Consistent Pose Representations},
  author  = {Wenhao Yan and Sheng Ye and Zhuoyi Yang and Jiayan Teng and ZhenHui Dong and Kairui Wen and Xiaotao Gu and Yong-Jin Liu and Jie Tang},
  journal = {arXiv preprint arXiv:2512.05905},
  year    = {2025}
}

@article{yan2026scail2,
  title   = {{SCAIL-2}: Unifying Controlled Character Animation with End-to-End In-Context Conditioning},
  author  = {Wenhao Yan and Fengjia Guo and Zhuoyi Yang and Jie Tang},
  journal = {arXiv preprint arXiv:2606.10804},
  year    = {2026}
}

@misc{minimax2026h3,
  title        = {{MiniMax-H3}},
  author       = {{MiniMax AI}},
  year         = {2026},
  howpublished = {\url{https://github.com/MiniMax-AI/MiniMax-H3}}
}

@article{yuan2026helios,
  title   = {{Helios}: Real Real-Time Long Video Generation Model},
  author  = {Shenghai Yuan and Yuanyang Yin and Zongjian Li and Xinwei Huang and Xiao Yang and Li Yuan},
  journal = {arXiv preprint arXiv:2603.04379},
  year    = {2026}
}

@article{jin2026waveforcing,
  title   = {{Wave Forcing}: Towards Speed-of-Light Streaming Video Generation},
  author  = {Yijie Jin and Yuxuan Liu and Jiajun Xu and Ye Huang and Chuzhi Wang and Jiayang Li and Ruiyang Chen and Chenling Hong and Xu Wang and Zhijie Deng},
  journal = {arXiv preprint arXiv:2611.00859},
  year    = {2026}
}

@article{jiang2025vace,
  title   = {{VACE}: All-in-One Video Creation and Editing},
  author  = {Zeyinzi Jiang and Zhen Han and Chaojie Mao and Jingfeng Zhang and Yulin Pan and Yu Liu},
  journal = {arXiv preprint arXiv:2503.07598},
  year    = {2025}
}

@article{hu2025hunyuancustom,
  title   = {{HunyuanCustom}: A Multimodal-Driven Architecture for Customized Video Generation},
  author  = {Teng Hu and Zhentao Yu and Zhengguang Zhou and Sen Liang and Yuan Zhou and Qin Lin and Qinglin Lu},
  journal = {arXiv preprint arXiv:2505.04512},
  year    = {2025}
}

@article{hu2025animateanyone2,
  title   = {{Animate Anyone 2}: High-Fidelity Character Image Animation with Environment Affordance},
  author  = {Li Hu and Guangyuan Wang and Zhen Shen and Xin Gao and Dechao Meng and Lian Zhuo and Peng Zhang and Bang Zhang and Liefeng Bo},
  journal = {arXiv preprint arXiv:2502.06145},
  year    = {2025}
}

@inproceedings{peebles2023dit,
  title     = {Scalable Diffusion Models with Transformers},
  author    = {William Peebles and Saining Xie},
  booktitle = ICCV,
  pages     = {4195--4205},
  year      = {2023}
}

@inproceedings{lipman2023flow,
  title     = {Flow Matching for Generative Modeling},
  author    = {Yaron Lipman and Ricky T. Q. Chen and Heli Ben-Hamu and Maximilian Nickel and Matt Le},
  booktitle = ICLR,
  year      = {2023}
}

@inproceedings{liu2023flow,
  title     = {Flow Straight and Fast: Learning to Generate and Transfer Data with Rectified Flow},
  author    = {Xingchao Liu and Chengyue Gong and Qiang Liu},
  booktitle = ICLR,
  year      = {2023}
}

@article{su2024roformer,
  title   = {{RoFormer}: Enhanced Transformer with Rotary Position Embedding},
  author  = {Jianlin Su and Murtadha Ahmed and Yu Lu and Shengfeng Pan and Wen Bo and Yunfeng Liu},
  journal = {Neurocomputing},
  volume  = {568},
  pages   = {127063},
  year    = {2024}
}

@inproceedings{hu2022lora,
  title     = {{LoRA}: Low-Rank Adaptation of Large Language Models},
  author    = {Edward J. Hu and Yelong Shen and Phillip Wallis and Zeyuan Allen-Zhu and Yuanzhi Li and Shean Wang and Lu Wang and Weizhu Chen},
  booktitle = ICLR,
  year      = {2022}
}

@article{huang2024iclora,
  title   = {{In-Context LoRA} for Diffusion Transformers},
  author  = {Lianghua Huang and Wei Wang and Zhi-Fan Wu and Yupeng Shi and Huanzhang Dou and Chen Liang and Yutong Feng and Yu Liu and Jingren Zhou},
  journal = {arXiv preprint arXiv:2410.23775},
  year    = {2024}
}

@inproceedings{yin2024dmd2,
  title     = {Improved Distribution Matching Distillation for Fast Image Synthesis},
  author    = {Tianwei Yin and Micha{\"e}l Gharbi and Taesung Park and Richard Zhang and Eli Shechtman and Fredo Durand and William T. Freeman},
  booktitle = NIPS,
  year      = {2024}
}

@inproceedings{song2023consistency,
  title     = {Consistency Models},
  author    = {Yang Song and Prafulla Dhariwal and Mark Chen and Ilya Sutskever},
  booktitle = {ICML},
  year      = {2023}
}

@inproceedings{meng2023distillation,
  title     = {On Distillation of Guided Diffusion Models},
  author    = {Chenlin Meng and Robin Rombach and Ruiqi Gao and Diederik Kingma and Stefano Ermon and Jonathan Ho and Tim Salimans},
  booktitle = CVPR,
  pages     = {14297--14306},
  year      = {2023}
}

@inproceedings{zhang2025iclight,
  title     = {Scaling In-the-Wild Training for Diffusion-based Illumination Harmonization and Editing by Imposing Consistent Light Transport},
  author    = {Lvmin Zhang and Anyi Rao and Maneesh Agrawala},
  booktitle = ICLR,
  year      = {2025}
}

@article{ravi2024sam2,
  title   = {{SAM 2}: Segment Anything in Images and Videos},
  author  = {Nikhila Ravi and Valentin Gabeur and Yuan-Ting Hu and Ronghang Hu and Chaitanya Ryali and Tengyu Ma and Haitham Khedr and Roman R{\"a}dle and Chloe Rolland and Laura Gustafson and others},
  journal = {arXiv preprint arXiv:2408.00714},
  year    = {2024}
}

@inproceedings{chen2025diffusionforcing,
  title     = {{Diffusion Forcing}: Next-Token Prediction Meets Full-Sequence Diffusion},
  author    = {Boyuan Chen and Diego Mart{\'\i}~Mons{\'o} and Yilun Du and Max Simchowitz and Russ Tedrake and Vincent Sitzmann},
  booktitle = NIPS,
  year      = {2024}
}

@inproceedings{tesch2025bedlam2,
  title     = {{BEDLAM}2.0: Synthetic Humans and Cameras in Motion},
  author    = {Joachim Tesch and Giorgio Becherini and Prerana Achar and Anastasios Yiannakidis and Muhammed Kocabas and Priyanka Patel and Michael J. Black},
  booktitle = {The Thirty-ninth Annual Conference on Neural Information Processing Systems Datasets and Benchmarks Track},
  year      = {2025},
  note      = {\url{https://bedlam2.is.tuebingen.mpg.de/}}
}

@article{hacohen2026ltx2,
  title   = {{LTX-2}: Efficient Joint Audio-Visual Foundation Model},
  author  = {Yoav HaCohen and Benny Brazowski and Nisan Chiprut and Yaki Bitterman and others},
  journal = {arXiv preprint arXiv:2601.03233},
  year    = {2026}
}

@misc{lightricks2026ltx25,
  title        = {{LTX-2.5}: Video, Audio \& World Simulation},
  author       = {{Lightricks}},
  year         = {2026},
  howpublished = {\url{https://huggingface.co/Lightricks/LTX-2.5}}
}

@article{hacohen2024ltxvideo,
  title   = {{LTX-Video}: Realtime Video Latent Diffusion},
  author  = {Yoav HaCohen and Nisan Chiprut and Benny Brazowski and Daniel Shalem and Dudu Moshe and Eitan Richardson and Eran Levin and Guy Shiran and Nir Zabari and Ori Gordon and Poriya Panet and Sapir Weissbuch and Victor Kulikov and Yaki Bitterman and Zeev Melumian and Ofir Bibi},
  journal = {arXiv preprint arXiv:2501.00103},
  year    = {2024}
}

@inproceedings{kingma2014vae,
  title     = {Auto-Encoding Variational Bayes},
  author    = {Diederik P. Kingma and Max Welling},
  booktitle = ICLR,
  year      = {2014}
}

@article{wu2025qwenimage,
  title   = {{Qwen-Image} Technical Report},
  author  = {Chenfei Wu and Jiahao Li and Jingren Zhou and Junyang Lin and Kaiyuan Gao and Kun Yan and Sheng-ming Yin and Shuai Bai and Xiao Xu and Yilei Chen and others},
  journal = {arXiv preprint arXiv:2508.02324},
  year    = {2025}
}

@misc{qwen2026image21,
  title        = {{Qwen-Image-2.1} and {Qwen-Image-2.1-Turbo}},
  author       = {{Qwen Team}},
  year         = {2026},
  howpublished = {\url{https://github.com/QwenLM/Qwen-Image-2.1}}
}

@misc{bfl2026flux3klein,
  title        = {{FLUX 3 Image Klein}},
  author       = {{Black Forest Labs}},
  year         = {2026},
  howpublished = {\url{https://bfl.ai/blog/flux-3-image-klein}}
}

@article{wang2004ssim,
  title   = {Image Quality Assessment: From Error Visibility to Structural Similarity},
  author  = {Zhou Wang and Alan C. Bovik and Hamid R. Sheikh and Eero P. Simoncelli},
  journal = {IEEE Transactions on Image Processing},
  volume  = {13},
  number  = {4},
  pages   = {600--612},
  year    = {2004}
}

@inproceedings{zhang2018lpips,
  title     = {The Unreasonable Effectiveness of Deep Features as a Perceptual Metric},
  author    = {Richard Zhang and Phillip Isola and Alexei A. Efros and Eli Shechtman and Oliver Wang},
  booktitle = CVPR,
  pages     = {586--595},
  year      = {2018}
}

@misc{lightx2v,
  title        = {{LightX2V}: Light Video Generation Inference Framework},
  author       = {{LightX2V Contributors}},
  year         = {2025},
  howpublished = {\url{https://github.com/ModelTC/lightx2v}}
}

@article{oquab2023dinov2,
  title   = {{DINOv2}: Learning Robust Visual Features without Supervision},
  author  = {Maxime Oquab and Timoth{\'e}e Darcet and Th{\'e}o Moutakanni and Huy V. Vo and Marc Szafraniec and Vasil Khalidov and Pierre Fernandez and Daniel Haziza and Francisco Massa and Alaaeldin El-Nouby and others},
  journal = {arXiv preprint arXiv:2304.07193},
  year    = {2023}
}

@inproceedings{chung2016syncnet,
  title     = {Out of Time: Automated Lip Sync in the Wild},
  author    = {Joon Son Chung and Andrew Zisserman},
  booktitle = {Workshop on Multi-view Lip-reading, ACCV},
  year      = {2016}
}

@article{carion2025sam3,
  title   = {{SAM 3}: Segment Anything with Concepts},
  author  = {Nicolas Carion and Laura Gustafson and Yuan-Ting Hu and Shoubhik Debnath and Ronghang Hu and Didac Suris and Chaitanya Ryali and Kalyan Vasudev Alwala and Haitham Khedr and Andrew Huang and others},
  journal = {arXiv preprint arXiv:2511.16719},
  year    = {2025}
}
}

\clearpage
\appendix
\renewcommand{\theHfigure}{supp.\arabic{figure}}
\renewcommand{\theHtable}{supp.\arabic{table}}
\renewcommand{\thefigure}{S\arabic{figure}}
\renewcommand{\thetable}{S\arabic{table}}
\setcounter{figure}{0}
\setcounter{table}{0}
\section*{Appendices}
\suppressfloats[t]

\section{Complete Per-Minute and Multi-Sequence Analysis of the Ten-Minute Ablation}
\label{sec:supp_long_ablation}

\begin{figure}[htbp]

\centering
\includegraphics[width=\textwidth]{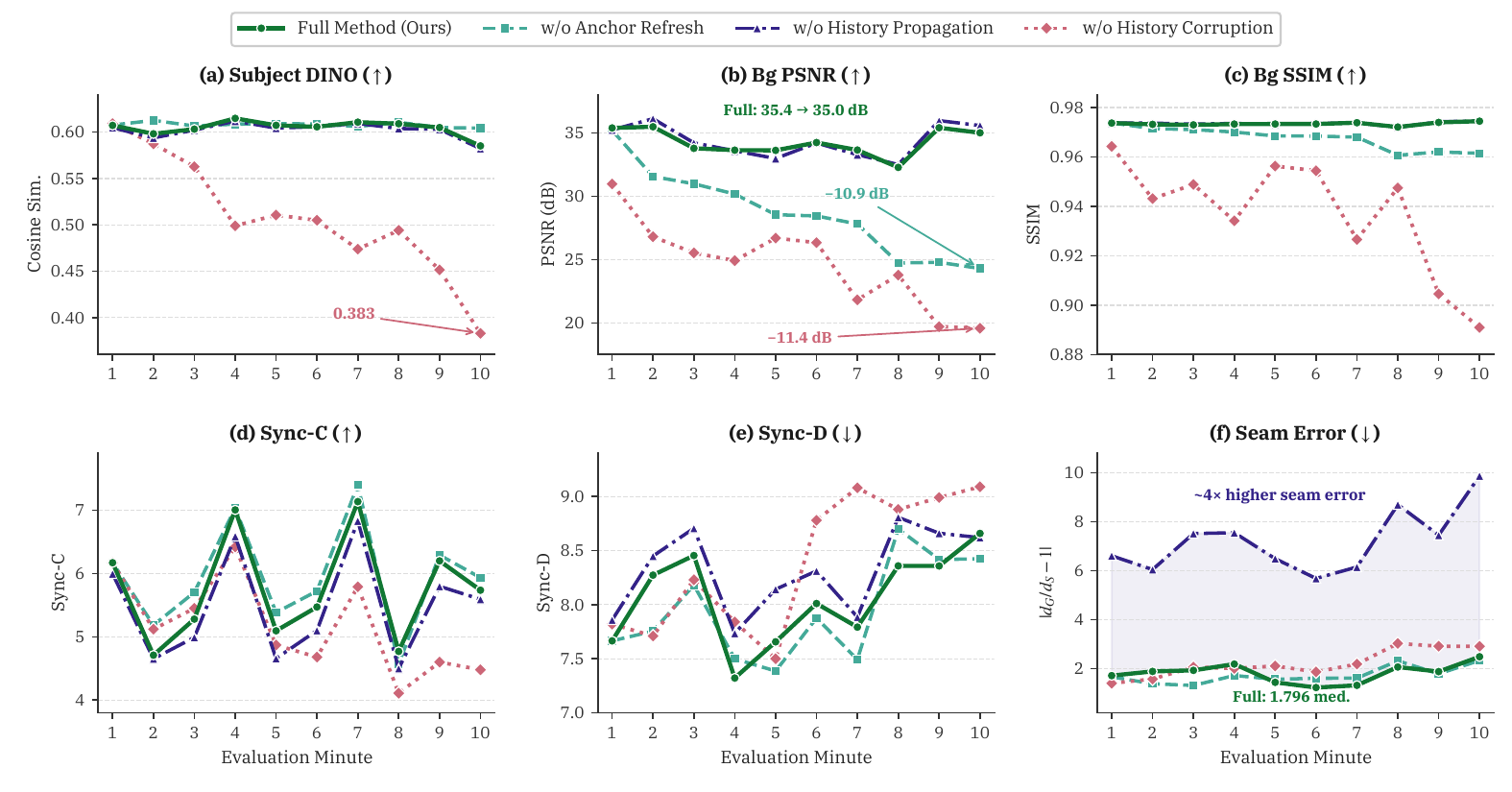}
\caption{Minute-by-minute trajectories across all six metrics of the ten-minute ablation in \cref{tab:ablation} (Minutes $1\text{--}10$ correspond to $0{:}00\text{--}1{:}00$ through $9{:}00\text{--}10{:}00$). Row $1$ tracks Subject DINO, Bg PSNR, and Bg SSIM: Full Method stays flat across all ten minutes ($35.40 \to 35.02\text{ dB}$ Bg PSNR, $0.9737 \to 0.9744$ Bg SSIM, $0.607 \to 0.585$ Subject DINO), whereas omitting anchor refresh degrades Bg PSNR monotonically by $-10.9\text{ dB}$ and omitting history corruption collapses Subject DINO ($0.609 \to 0.383$), Bg PSNR ($-11.4\text{ dB}$), and Bg SSIM ($0.9642 \to 0.8910$). Row $2$ tracks Sync-C, Sync-D, and Seam Error ($|d_G/d_S - 1|$): omitting history propagation keeps Seam Error near $5.7\text{--}9.9$ throughout all ten minutes ($\sim 4\times$ higher than Full Method), omitting history corruption degrades Sync-C/D to $4.48 / 9.09$ by Minute $10$, and Full Method sustains consistent lip sync and boundary continuity.}
\label{fig:supp_10m_curves}
\end{figure}

\begin{figure*}[!tbp]

\centering
\includegraphics[width=\textwidth]{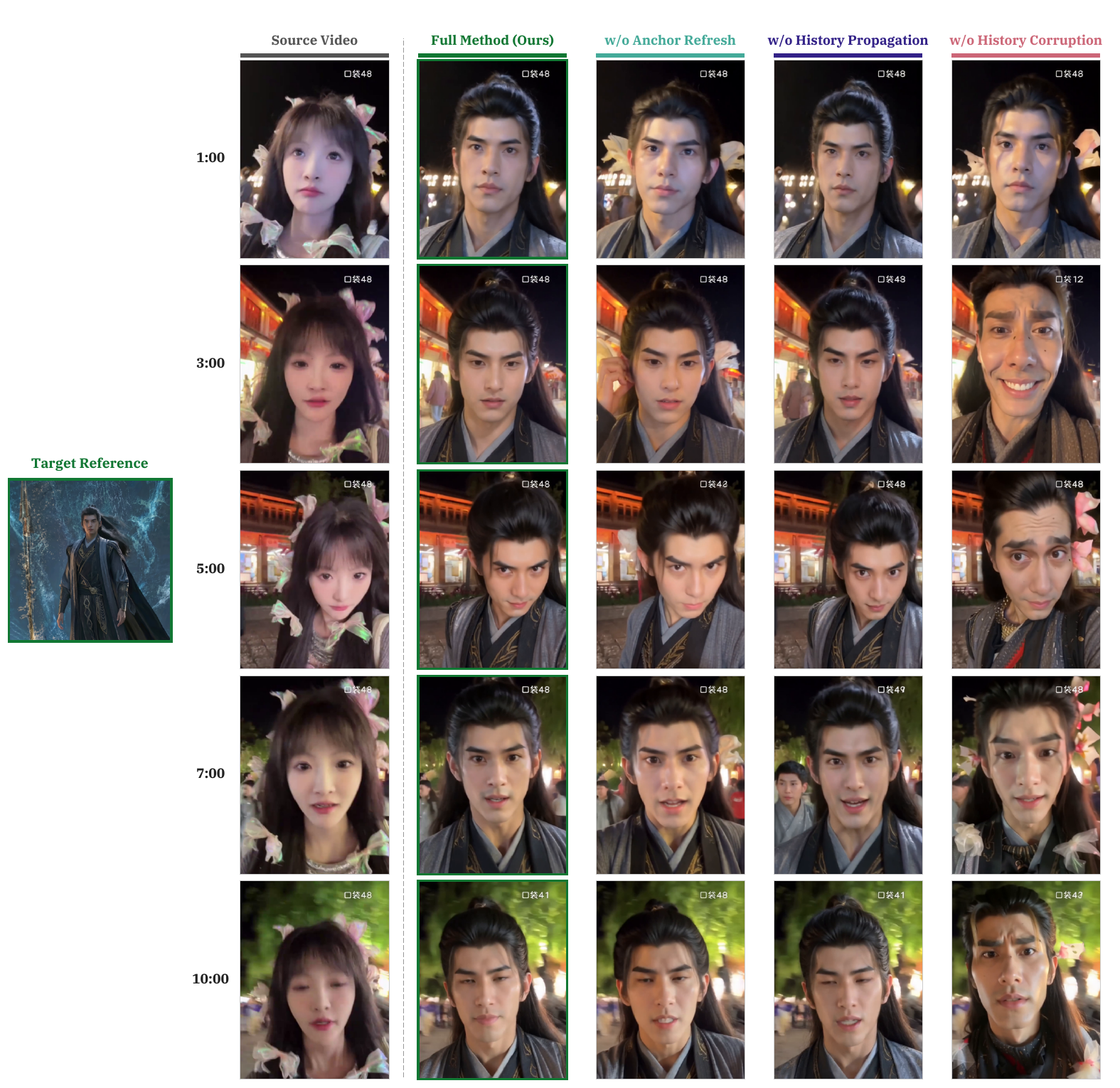}
\caption{Ten-minute visual ablation on Sequence $1$ (target reference on the left; outdoor night moving portrait, rounded to whole minutes $1{:}00$ to $10{:}00$, female-to-male character swap under shifting lantern and foliage illumination). Full Method preserves target identity, costume details, and ambient lighting while cleanly removing source hair accessories across all ten minutes. Omitting anchor refresh retains source ribbon artifacts at $1{:}00$, hallucinates an extraneous hand near the ear at $3{:}00$, and drifts in facial lighting. Omitting history propagation preserves single-frame sharpness at isolated keyframes yet hallucinates an unprompted bystander behind the shoulder at $7{:}00$ and snaps abruptly at chunk seams (\cref{fig:supp_seams}). Omitting history corruption exhibits progressive facial deformation and source-accessory bleed-through from $3{:}00$ onward.}
\label{fig:supp_qual_seq1}
\end{figure*}

\begin{figure*}[!tbp]

\centering
\includegraphics[width=\textwidth]{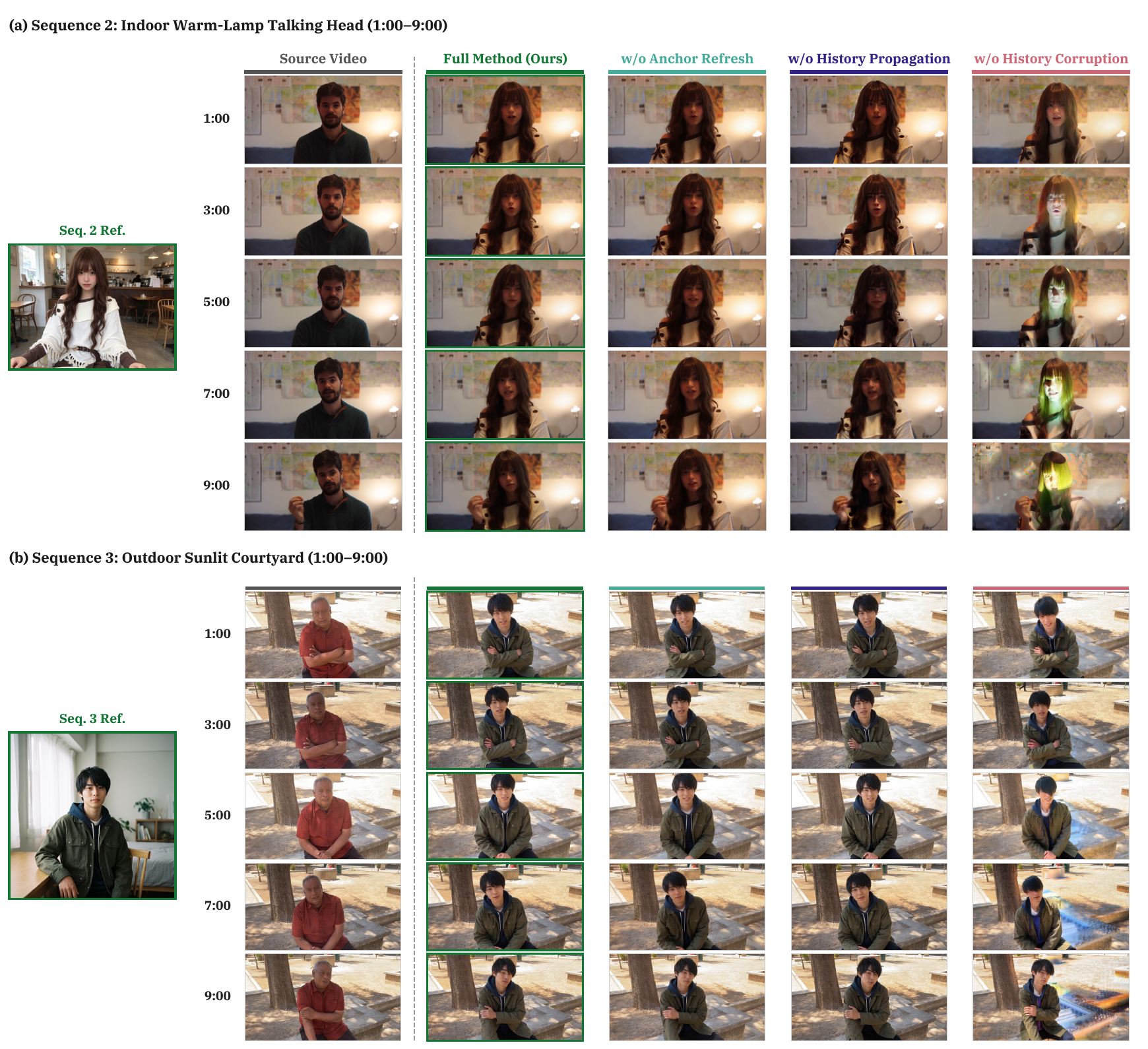}
\caption{Ten-minute visual ablations on Sequence $2$ (top, indoor warm-lamp talking head, $1{:}00$ to $9{:}00$) and Sequence $3$ (bottom, outdoor sunlit courtyard, $1{:}00$ to $9{:}00$), with each sequence's target reference shown on the left. In Sequence $2$, omitting anchor refresh causes progressive illumination and wall-background drift ($-10.9\text{ dB}$ Bg PSNR), while omitting history corruption escalates from facial washout at $3{:}00$ to severe green glow and color saturation collapse at $5{:}00\text{--}9{:}00$. In Sequence $3$, omitting history corruption accumulates structured blue-orange grid artifacts across the stone bench and clothing from $5{:}00$ to $9{:}00$. Full Method remains visually consistent across all timestamps in both sequences.}
\label{fig:supp_qual_seq23}
\end{figure*}

\begin{figure*}[!tbp]

\centering
\includegraphics[width=\textwidth]{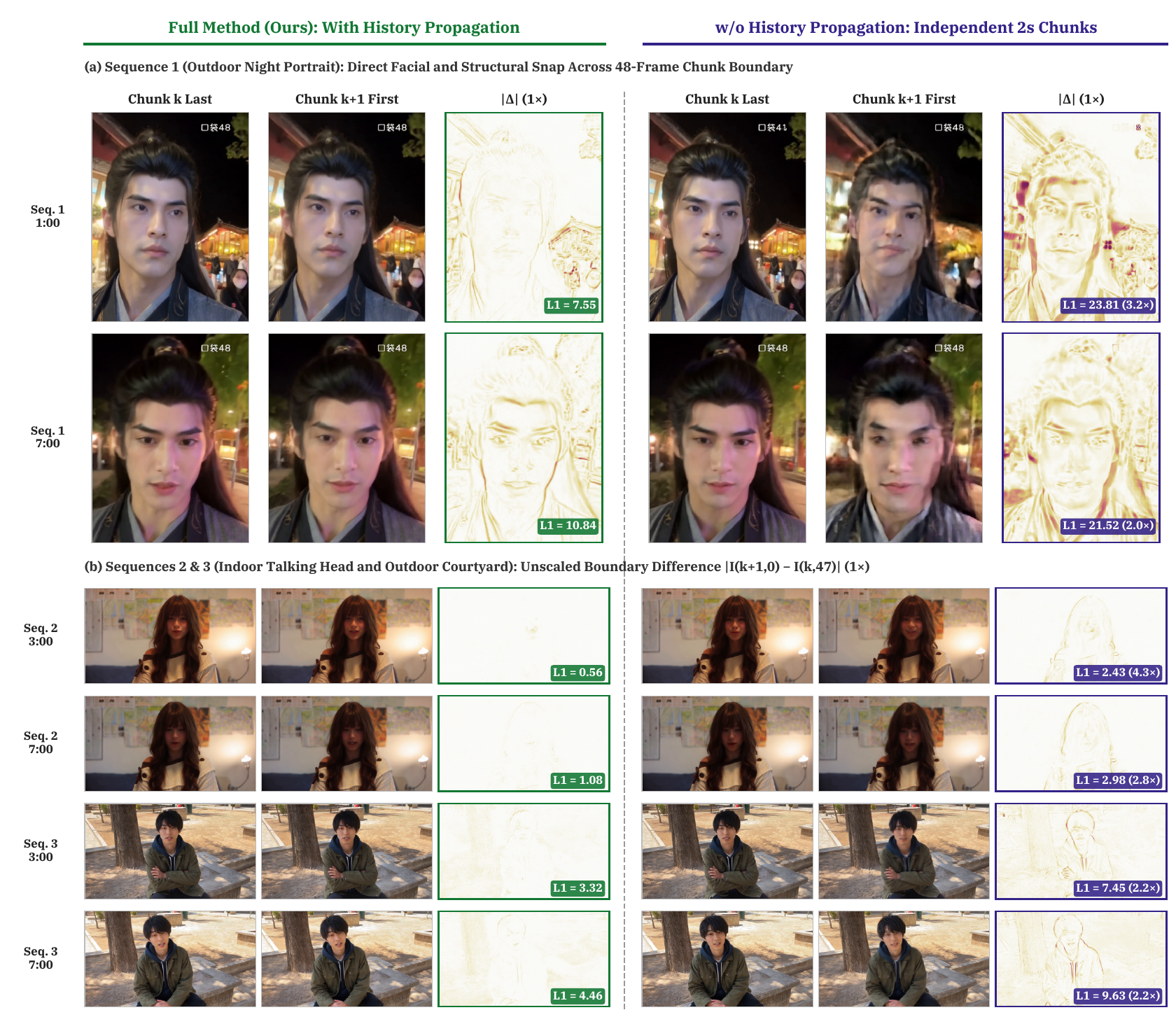}
\caption{Cut-free $48$-frame chunk-boundary seam comparisons (last frame of chunk $k$ to first frame of chunk $k+1$) across all three ten-minute sequences between Full Method (left) and w/o History Propagation (right), accompanied by unscaled ($1\times$) per-pixel absolute RGB difference maps $|\Delta|$ and mean L1 pixel difference on $[0, 255]$. Without history propagation, independent $2\text{s}$ chunk synthesis causes abrupt facial structure snaps in Sequence $1$ ($2.0\text{--}3.2\times$ higher L1) and pronounced hair, clothing, and lighting discontinuities in Sequences $2$ and $3$ ($2.2\text{--}4.3\times$ higher L1), matching the Seam Error jump ($1.796 \to 6.987$) in \cref{tab:supp_ablation_ext}.}
\label{fig:supp_seams}
\end{figure*}

Complementing the compact aggregate summary in \cref{tab:ablation} of the main paper, this section provides the complete quantitative and visual evidence supporting the main text: (i) the six-metric aggregate reference table in \cref{tab:supp_ablation_ext} aligned one-to-one with the six panels of \cref{fig:supp_10m_curves}; (ii) minute-by-minute trajectories across all six ablation metrics in \cref{fig:supp_10m_curves}; (iii) synchronized five-timestamp visual comparisons across all three $10$-minute evaluation sequences (\cref{fig:supp_qual_seq1,fig:supp_qual_seq23}); and (iv) cut-free chunk-boundary seam comparisons between the full method and the variant without history propagation across all three sequences (\cref{fig:supp_seams}).

\begin{table}[htbp]

\centering

\footnotesize
\setlength{\tabcolsep}{7.5pt}
\begin{tabular}{lcccccc}
\toprule
Variant & Subject DINO$\uparrow$ & Bg PSNR$\uparrow$ & Bg SSIM$\uparrow$ & Sync-C$\uparrow$ & Sync-D$\downarrow$ & Seam Error$\downarrow$ \\
\midrule
\rowcolor{paperblue!10}
Full Method (Ours) & 0.6046 & 34.26 & 0.9734 & 5.757 & 8.055 & 1.796 \\
w/o Anchor Refresh & \textbf{0.6079} & 28.66 & 0.9675 & \textbf{5.939} & \textbf{7.940} & \textbf{1.643} \\
w/o History Corruption & 0.5076 & 24.62 & 0.9371 & 5.168 & 8.391 & 2.205 \\
w/o History Propagation & 0.6021 & \textbf{34.38} & \textbf{0.9735} & 5.471 & 8.317 & 6.987 \\
\bottomrule
\end{tabular}
\captionsetup{position=bottom}
\caption{Ten-minute ablation summary across all three sequences, aligned one-to-one with the six metrics plotted in \cref{fig:supp_10m_curves} and reported in \cref{tab:ablation} of the main paper. All four variants share the initial segment in Minute $1$ and are evaluated across all ten $1$-minute windows (Seam Error reports the median across measured cut-free chunk seams).}
\label{tab:supp_ablation_ext}
\end{table}

\paragraph{Temporal Divergence Behind Ten-Minute Averages}
Consistent with \cref{sec:ablation} of the main paper, the three $10$-minute evaluation sequences are continuous, cut-free real-world videos spanning distinct lighting, motion, and framing regimes: an outdoor night moving portrait with strong background lighting shifts (Sequence $1$, \cref{fig:supp_qual_seq1}), an indoor warm-lamp talking head (Sequence $2$, \cref{fig:supp_qual_seq23}a), and an outdoor sunlit courtyard sequence (Sequence $3$, \cref{fig:supp_qual_seq23}b). Evaluating all four variants under identical $2\text{s}$ ($48$-frame) chunk schedules, references, and prompts exposes four complementary findings that aggregate averages alone obscure:
\begin{itemize}
\item Full Method sustains flat trajectories from Minute $1$ to Minute $10$ across every metric (\cref{fig:supp_10m_curves}, \cref{tab:supp_ablation_ext}): Subject DINO remains steady ($0.6046$ mean, $0.585$ at Minute $10$), background PSNR changes by only $-0.38\text{ dB}$ ($35.40 \to 35.02\text{ dB}$), background SSIM holds at $0.9734$, Seam Error stays low at $1.796$, and Sync-C/D remains steady ($5.757 / 8.055$).
\item Removing periodic anchor refresh relies solely on the initial $t=0$ anchor. On cut-free continuous shots, autoregressive history propagation carries target identity forward along the shot; however, lacking refreshed scene grounding causes exposure and background errors to accumulate monotonically across $300$ chunks, reducing background PSNR every minute from $35.22\text{ dB}$ to $24.30\text{ dB}$ ($-10.92\text{ dB}$) and lowering background SSIM to $0.9675$. Visually, it also permits local artifact persistence and lighting drift under changing night backgrounds (\cref{fig:supp_qual_seq1}, $1{:}00$ and $3{:}00$). In multi-shot videos with camera cuts or subject re-entry (such as \cref{fig:teaser,fig:qual_main}), periodic anchor refresh additionally supplies updated viewpoint and scale constraints whenever the scene changes.
\end{itemize}

\begin{itemize}
\item Removing history corruption exposes autoregressive rollout to unmodeled exposure and texture drift: background PSNR drops from $30.97\text{ dB}$ to $19.58\text{ dB}$ ($-11.39\text{ dB}$), background SSIM falls from $0.9642$ to $0.8910$, Subject DINO drops from $0.609$ to $0.383$, Sync-C/D degrades to $4.48 / 9.09$ by Minute $10$, and Seam Error climbs to $2.205$ (\cref{fig:supp_10m_curves}, \cref{tab:supp_ablation_ext}). Across the three sequences, collapse manifests as facial deformation and source-accessory bleed-through in Sequence $1$ (\cref{fig:supp_qual_seq1}), neon-green illumination saturation in Sequence $2$ (\cref{fig:supp_qual_seq23}a), and structured blue-orange bench artifacts in Sequence $3$ (\cref{fig:supp_qual_seq23}b).
\end{itemize}

\begin{itemize}
\item Removing history propagation synthesizes each $2\text{s}$ chunk independently from its anchor and source chunk. While per-frame background fidelity stays high ($34.38\text{ dB}$ PSNR, $0.9735$ SSIM), Seam Error spikes to $5.7\text{--}9.9$ across every minute (median $6.987$, nearly $4\times$ higher than Full Method) while Sync-C drops from $5.757$ to $5.471$. Inspecting adjacent cut-free boundary frames in \cref{fig:supp_seams} directly reveals the resulting failure mode: abrupt facial-structure snaps in Sequence $1$ ($2.0\text{--}3.2\times$ higher L1) and distinct hair, garment, and lighting jumps in Sequences $2$ and $3$ ($2.2\text{--}4.3\times$ higher L1), alongside occasional unprompted background hallucinations (\cref{fig:supp_qual_seq1}, $7{:}00$).
\end{itemize}

\begin{figure*}[!tbp]

\centering
\includegraphics[width=\textwidth]{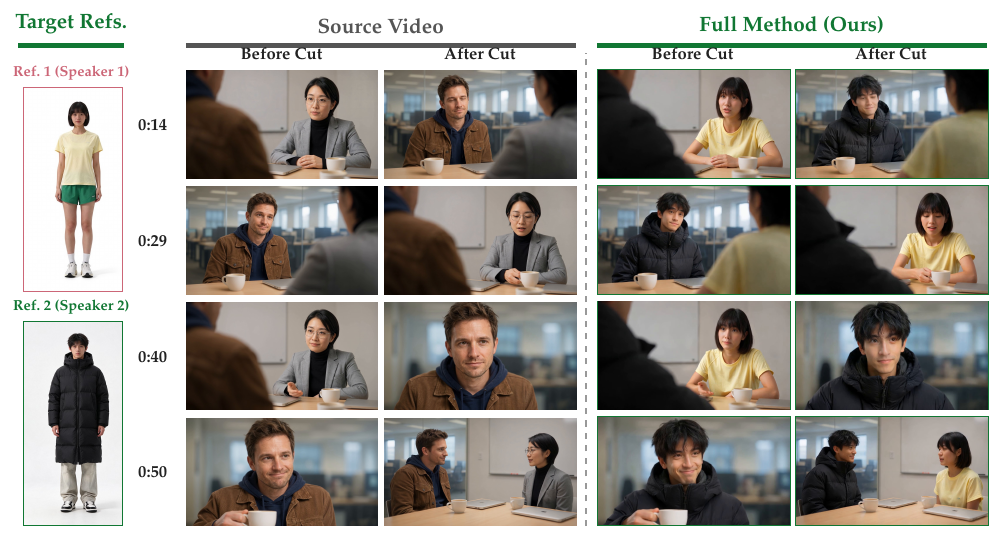}
\caption{Four hard shot-cut transitions ($0{:}14, 0{:}29, 0{:}40,$ and $0{:}50$) comparing Before Cut and After Cut frames for Source Video and Full Method (with periodic anchor refresh) on a $60\text{s}$ two-subject office interview, with the two assigned target references shown on the left (Ref.\ $1$ for Speaker $1$, Ref.\ $2$ for Speaker $2$). Across over-the-shoulder speaker reversals ($0{:}14, 0{:}29$), a close-up transition ($0{:}40$), and a wide two-shot ($0{:}50$), Full Method refreshes the anchor upon each shot change to preserve distinct per-character identity assignment—including foreground silhouettes and simultaneous two-person framing—along with consistent background layout and lighting.}
\label{fig:supp_anchor_cuts}
\end{figure*}

\paragraph{Periodic Anchor Refresh in Multi-Shot and Multi-Subject Videos}
While the cut-free single-shot evaluation in \cref{tab:ablation} shows that omitting periodic anchor refresh retains competitive Subject DINO ($0.6079$) via uninterrupted history propagation (at the cost of $-10.9\text{ dB}$ background PSNR drift), periodic anchor refresh becomes particularly important once a video contains hard shot cuts or multiple distinct target characters. \cref{fig:supp_anchor_cuts} illustrates Full Method across four hard shot-cut transitions in a $60\text{s}$ two-subject office interview alternating between two speakers assigned to two distinct reference characters: Speaker $1$ (Ref.\ $1$, wearing a pale yellow T-shirt and green shorts) and Speaker $2$ (Ref.\ $2$, wearing a long black hooded puffer coat). Across every cut—over-the-shoulder reversals from Speaker $1$ to Speaker $2$ ($0{:}14$) and back ($0{:}29$), a transition to a close-up of Speaker $2$ ($0{:}40$), and a final cut to a wide two-shot ($0{:}50$)—Full Method refreshes the anchor on the incoming shot to maintain distinct per-character identity assignment (including over-the-shoulder foreground silhouettes), clothing consistency, and scene lighting. Notably, in the wide two-shot at $0{:}50$, both target identities appear simultaneously in their correct seating positions with preserved background geometry.

\section{Architecture, Unified IC-LoRA, and 3D RoPE Details}
\label{sec:supp_arch}

\paragraph{Backbone, Precision, and Target Modules}
We build \paper on the LTX-2.5 $22\text{B}$ audio-visual Diffusion Transformer (DiT) development backbone (\texttt{ltx-2.5-22b-dev-transformer-bf16})~\cite{hacohen2026ltx2,lightricks2026ltx25}. During training, the frozen $22\text{B}$ base weights are quantized with FP8-Quanto while all trainable LoRA adapters, slot embeddings, and distillation auxiliary weights remain in BF16 mixed precision. During inference, we merge the adapted weights into the backbone and execute in native BF16 without autocast. The causal 3D convolutional VAE encodes and decodes video segments with a $2\text{s}$ ($6$-latent) left temporal context window and $0\text{s}$ right context window, mapping an $F$-frame $H\times W$ clip to latent dimensions $f = 1 + (F-1)/8$, $h = H/32$, $w = W/32$, and $c = 128$. Clean source audio ($\sigma=0$) enters through audio-to-video cross-attention without audio generation.

We train a single rank-$256$ ($\alpha = 256$) unified IC-LoRA~\cite{huang2024iclora} jointly from scratch across reference-guided anchoring (image mode) and source-guided temporal synthesis (video mode). Pure-audio branches (audio self-attention, text-to-audio cross-attention, audio feed-forward, and audio-only projections) remain frozen alongside the base backbone, while LoRA adapters attach to all video-interacting linear layers: spatial-temporal self-attention (\texttt{attn1}), text-to-video cross-attention (\texttt{attn2}), bidirectional audio-video cross-attention (\texttt{audio\_to\_video\_attn} and \texttt{video\_to\_audio\_attn}, each across \texttt{q}, \texttt{k}, \texttt{v}, \texttt{out}, and \texttt{gate}), video feed-forward layers (\texttt{ff}), video and cross-modal AdaLN modulation layers, and \texttt{patchify\_proj}/\texttt{proj\_out}, totaling $1{,}076$ adapted linear layers. For anchoring, $5$ learnable reference slot embedding tensors (\texttt{reference\_slot\_embedding}) index multiple reference views or characters; these $5$ anchoring-only tensors are stripped during synthesis inference, keeping all $1{,}076$ shared LoRA layers bit-wise identical across both tasks. \cref{tab:supp_hyper} lists full hyperparameters for both training stages.

\begin{table*}[!tbp]

\centering

\begin{adjustbox}{max width=\linewidth}
\begin{tabular}{lcc}
\toprule
Hyperparameter & Unified Joint Fine-Tuning & $4$-Step Wavefront Distillation \\
\midrule
Base Backbone & LTX-2.5 $22\text{B}$ Dev (FP8-Quanto) & Fine-Tuned Unified Model \\
Trainable LoRA Rank / Alpha & $r=256$ / $\alpha=256$ & $r=256$ / $\alpha=256$ \\
Target Modules & Video + A/V layers ($1{,}076$ linear) & Video + A/V layers ($1{,}076$ linear) \\
Slot Embeddings & $5$ learnable tensors (anchoring only) & Stripped during synthesis \\
Optimizer & AdamW & AdamW (Gen / Fake-Score / Disc) \\
Learning Rate & $1\times 10^{-4}$ & $5\times 10^{-6}$ (all three networks) \\
Task Mixing Ratio & $1:3$ (image batch every $4$ steps) & $1:1$ (Task : Teacher T2V/I2V) \\
Batch Size $\times$ Grad Accum & $2$ (Img) / $1\times 3$ (Vid, $8$ GPUs) & $1\times 1$ ($8$ GPUs) \\
Batching & Resolution-homogeneous & Resolution-homogeneous \\
Training Steps & $5{,}000$ & $10{,}000$ ($4$ Fake/Disc per Gen) \\
Adversarial Loss Weight & -- & $0.03$ (full-param discriminator) \\
Timestep / Noise Schedule & Shifted Logit-Norm & $\{1.0, 0.9375, 0.8333, 0.625, 0\}$ \\
History Timestep Conditioning & Fixed at $0$ (clean-context rule) & Overridden to $\sigma_{s+1}$ (via \cref{eq:traj_hist}) \\
\bottomrule
\end{tabular}
\end{adjustbox}
\captionsetup{position=bottom}
\caption{Complete training hyperparameters across unified joint fine-tuning and $4$-step wavefront distillation.}
\label{tab:supp_hyper}
\end{table*}

\paragraph{3D RoPE Coordinate Offsets and History Corruption Schedules}
For the non-overlapping 3D RoPE layouts of \cref{eq:rope_img,eq:rope_vid}, every token takes midpoint coordinates $(\tau, y, x)$ in seconds and pixels normalized against upper bounds $(20\text{s}, 2048, 2048)$. In both anchoring (\cref{eq:x_anc}) and synthesis (\cref{eq:x_syn}), the horizontal source offset is $\Delta_W = 2048$ pixels ($\Delta_W \ge W$), keeping source and target horizontal intervals disjoint while preserving row alignment for lighting and background transfer. In anchoring, each reference occupies a separate negative temporal slot $-r \in [-R, -1]$. In synthesis, each chunk resets its local temporal origin, placing the anchor at $\tau \in [0, 1/24)\text{s}$, followed by temporal gap $\Delta_{\text{gap}} = 80/24\text{s}$ before $f_h = 3$ historical latents ($24$ frames, $1\text{s}$; $f_h = 0$ on $k=0$) and target chunk $\bm{z}_\sigma^{(k)}$.

During history corruption in joint fine-tuning (\cref{eq:hist_corrupt}), continuation samples drop the entire history with probability $0.15$ (retaining only the anchor), keep clean history with probability $0.10$, or inject per-latent uniform noise $\sigma_h \sim \mathcal{U}(0, 1/3)$ on the remaining $75\%$ while holding conditioning timestep at $0$ (no noise is added at inference). Simultaneously, history frames receive precomputed RGB color-drift augmentations with probability $0.50$, combining Lab shifts ($\Delta L \pm 6$, $\Delta a \pm 4$, $\Delta b \pm 10$), saturation scaling ($\times[0.65, 1.45]$), exposure scaling ($\times 2^{[-0.3, 0.3]}$), and Gaussian blur ($\sigma \in [0.6, 1.6]$ with $50\%$ probability) under both constant-offset (v1) and zero-to-full linear-ramp (v2) schedules across the $1\text{s}$ history window.

\paragraph{Wavefront Distillation Objective}
During $4$-step wavefront distillation (\cref{fig:framework}b, \cref{tab:supp_hyper}), we optimize the generator LoRA with Improved Distribution Matching Distillation (DMD2)~\cite{yin2024dmd2} paired with a full-parameter discriminator (adversarial weight $0.03$) and a rank-$256$ fake-score LoRA. Each batch mixes task data and teacher-generated T2V/I2V data at $1:1$. Both the fake-score LoRA and discriminator update $4$ times per generator step at learning rate $5\times 10^{-6}$, while target noise is drawn from $\{\sigma_0, \sigma_1, \sigma_2, \sigma_3\}$ and intermediate history is noised to $\sigma_{s+1}$ via \cref{eq:rectified_flow} with conditioning timestep $\sigma_{s+1}$ (\cref{eq:traj_hist}).

\section{Reverse-Paired Data Pipeline and Structured Prompting}
\label{sec:supp_prompt}

\paragraph{Periodic Anchor Refresh and Pseudo First Frame}
At the start of each fixed $2\text{s}$ streaming chunk $k$, \paper combines lightweight visual triggers (abrupt frame changes, dissimilarity to the currently buffered anchor, or exceeding a duration limit) with the resident VLM (Gemma-4-31B-it on GPU 5, verifying whether user-specified targets are visible in the incoming keyframe) to decide whether to refresh $\hat{\bm{z}}^{\text{anc}}$ or reuse the previous anchor. When the target leaves the frame, refresh pauses and synthesis follows the source background; upon re-entry or scene transitions, GPU 6 runs reference-guided anchoring asynchronously while synthesis retains prior history $\bm{z}^{\text{hist}}$. Because the causal 3D VAE encodes only the very first frame ($t=0$) of a video into a standalone single-frame latent ($f = 1 + (F-1)/8$) while subsequent chunks are encoded causally without this boundary discontinuity, prepending a single duplicate of frame $0$ once at the start of the source video and discarding its decoded output frame (pseudo first frame) eliminates the $t=0$ boundary artifact across the entire rollout.

\paragraph{Four-Step Reverse-Paired Video Construction}
Each real shot undergoes four automated stages (\cref{fig:data_pipeline}):
(1) Keyframe and Subject Selection: Frame $0$ serves as keyframe (reversing the clip temporally if faces appear only at the end). Gemma-4-31B-it selects primary subject $A$, while target identity $B$ is drawn without replacement from $30\text{k}$ multi-view character sheets synthesized via FLUX.3 klein and verified by Qwen3-VL-8B / Gemma-4-31B-it.
(2) Keyframe Replacement and Four-Stage Filtering: HunyuanImage-3.5 replaces $A$ with $B$ (up to $3$ retries), filtered sequentially by ArcFace cosine similarity $< 0.24$, YOLOX-L box $\text{IoU} \ge 0.3$, Gemma-4-31B-it pose/expression and reference consistency, and thinking-enabled Gemma-4-31B-it bystander/background preservation audit.
(3) Mask-Guided Video Propagation: SeC-4B propagates frame-wise masks to SCAIL-2 $14\text{B}$ (replacement mode) and MoCha over clips of at most $121$ frames; clips from the same source video are concatenated.
(4) Disappearance Truncation: Chained box matching ($\text{IoU} \ge 0.3$) truncates segments where the target disappears for $3$ consecutive frames while present in the real video. Training swaps input and target so authentic real footage is always $\mathcal{V}^{\text{gt}}$.

\begin{figure*}[!tbp]

\centering
\includegraphics[width=\textwidth]{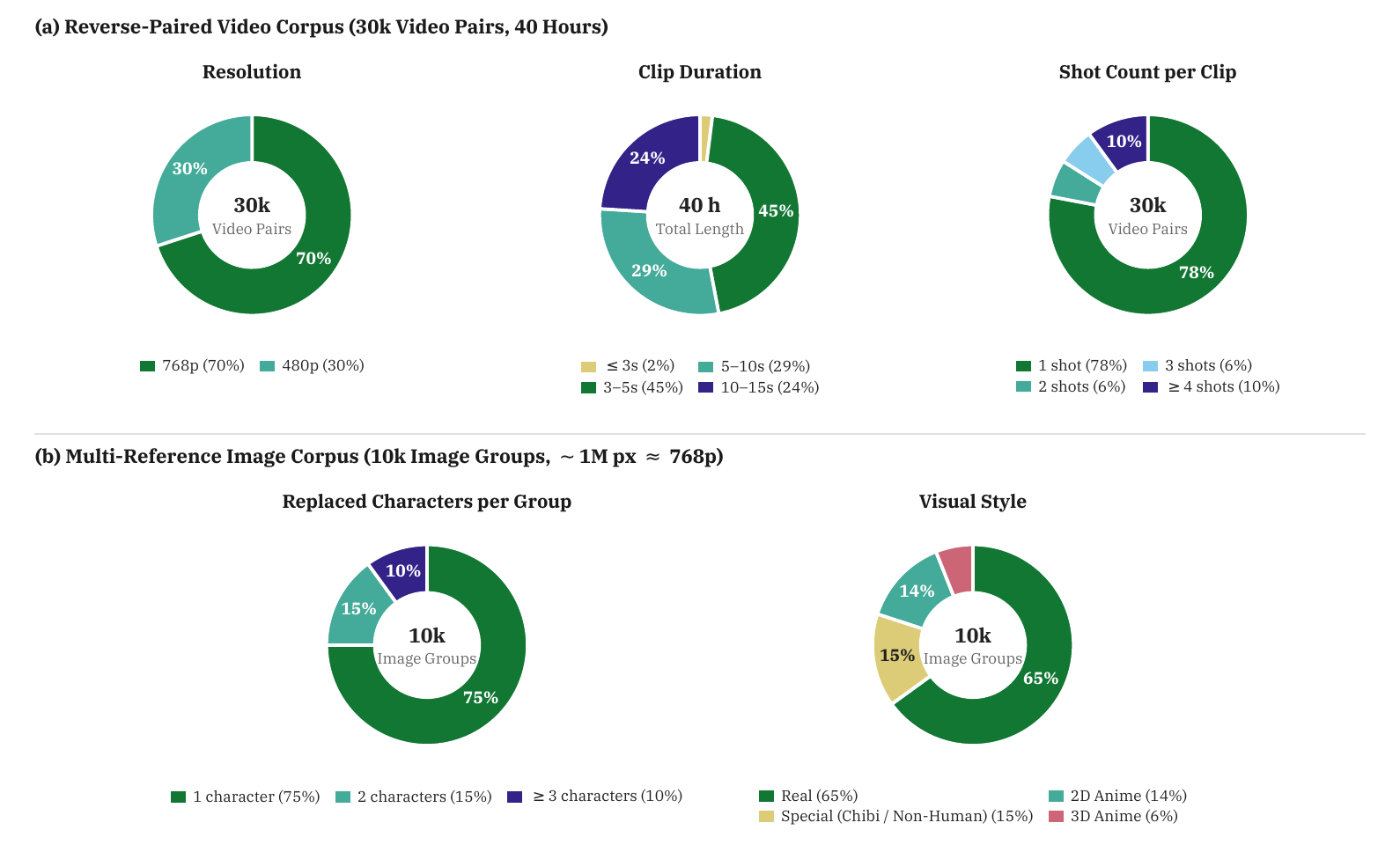}
\caption{Distribution of the \paper training corpus: (a) $30\text{k}$ reverse-paired video clips ($40$ hours total) broken down by resolution ($768\text{p}$ vs.\ $480\text{p}$), clip duration, and shot count; (b) $10\text{k}$ multi-reference image groups (trained at $\sim 1\text{M}$-pixel resolution, roughly equivalent to $768\text{p}$ video) broken down by number of replaced characters and visual style (photorealistic, special stylized/chibi/non-human cartoon, 2D anime, and 3D anime).}
\label{fig:supp_data_dist}
\end{figure*}

\paragraph{Dataset Distribution and Visibility-Aware Prompting}
\cref{fig:supp_data_dist} summarizes the statistical breakdown of the \paper training corpus, consisting of $30\text{k}$ reverse-paired video clips ($40\text{ hours}$) and $10\text{k}$ multi-reference image groups. In the video corpus, $70\%$ of clips are at $768\text{p}$ and $30\%$ at $480\text{p}$; durations span $\le 3\text{s}$ ($2\%$), $3\text{--}5\text{s}$ ($45\%$), $5\text{--}10\text{s}$ ($29\%$), and $10\text{--}15\text{s}$ ($24\%$); and shot structures cover single-shot clips ($78\%$) alongside multi-shot sequences with $2$ ($6\%$), $3$ ($6\%$), and $\ge 4$ shots ($10\%$). All image groups are trained at roughly $1\text{M}$-pixel resolution (comparable to $768\text{p}$ video), spanning single-character ($75\%$), two-character ($15\%$), and $\ge 3$-character ($10\%$) replacement across photorealistic ($65\%$), special stylized characters including chibi and non-human cartoon figures ($15\%$), 2D anime ($14\%$), and 3D anime ($6\%$). Upstream video pairs undergo multi-stage filtering (YOLO11x + BoT-SORT, TIPSv2 perceptual distance, OSNet association, SAM3 segmentation, and Gemma-4-31B-it verification, $91.4\%\text{--}92.0\%$ retention). Multi-view $4$-grid character sheets are synthesized via Qwen-Image-2.1-Turbo and audited twice by Gemma-4-31B-it. In video mode, source-guided temporal synthesis uses a fixed single-sentence prompt:
\begin{quote}
\footnotesize\ttfamily
Replace the characters in <Video 1> with <Picture 1>.
\end{quote}
In image mode (reference-guided anchoring), Gemma-4-31B-it (FP8) generates a visibility-aware three-part editing prompt:
\begin{quote}
\raggedright\footnotesize\ttfamily
\#\# Source image\\
<Person 1>: \{source appearance\}.\\
\{scene\} <Person 1>, \{source appearance\}, \{position\}, \{action\}. \{other people: appearance, position, action.\} \{background\}\\[0.3em]
\#\# References\\
<Reference 1>: \{reference description\}.\\[0.3em]
\#\# Edited image\\
\{scene\} <Reference 1>, \{rewritten reference appearance\}, \{position\}, \{action\}. \{other people unchanged\} \{background\}
\end{quote}
The \texttt{Edited image} section reuses the exact same scene caption as \texttt{Source image}, replacing only each target subject span with \texttt{<Reference $k$>} and its visibility-rewritten appearance (omitting attributes occluded in the current view, such as faces on back views or footwear on half-body shots) while keeping all remaining text verbatim. For multi-character replacement, targets and references are indexed sequentially as $k = 1, \dots, m$ (\texttt{<Person $k$>} paired with \texttt{<Reference $k$>}), and all prompts undergo full-dataset VLM visibility auditing.

\section{Wavefront Runtime on Six H100 GPUs and Evaluation Protocols}
\label{sec:supp_runtime}

\paragraph{Stage-by-Round Wavefront Equivalence}
Both anchoring and synthesis use the $4$-step noise schedule $(\sigma_0, \dots, \sigma_4) = (1.0, 0.9375, 0.8333, 0.625, 0.0)$ with CFG scale $1.0$; anchoring runs deterministic Euler ($\eta = 0$), while video synthesis supports both ancestral Euler and deterministic Euler ($\eta = 0$). Because GPU $g = s+1$ processes chunk $k = r - s$ in round $r$ using its locally retained $f_h = 3$ latent tail ($\sim 1\text{ MB}$) from chunk $k-1$ completed on the same GPU in round $r-1$ (\cref{tab:supp_wavefront}), the history tail never crosses inter-GPU interconnects and no KV-cache refresh replica is needed (cutting DiT replicas from $S+1$~\cite{jin2026waveforcing} to $S=4$). Across consecutive streaming chunks, the $4$-GPU wavefront schedule is mathematically equivalent to single-GPU sequential execution.

\begin{table}[!htbp]

\centering
\footnotesize
\setlength{\tabcolsep}{2pt}

\begin{adjustbox}{max width=\linewidth}
\begin{tabular}{lccccccc}
\toprule
GPU / Stage & $r=0$ & $r=1$ & $r=2$ & $r=3$ & $r=4$ & $r=5$ & $\cdots$ \\
\midrule
\shortstack[l]{GPU 1 ($s=0$)\\$\sigma_0 \to \sigma_1$} & $(0, 0)$ & $(1, 0)$ & $(2, 0)$ & $(3, 0)$ & $(4, 0)$ & $(5, 0)$ & $\cdots$ \\
\shortstack[l]{GPU 2 ($s=1$)\\$\sigma_1 \to \sigma_2$} & -- & $(0, 1)$ & $(1, 1)$ & $(2, 1)$ & $(3, 1)$ & $(4, 1)$ & $\cdots$ \\
\shortstack[l]{GPU 3 ($s=2$)\\$\sigma_2 \to \sigma_3$} & -- & -- & $(0, 2)$ & $(1, 2)$ & $(2, 2)$ & $(3, 2)$ & $\cdots$ \\
\shortstack[l]{GPU 4 ($s=3$)\\$\sigma_3 \to \sigma_4$} & -- & -- & -- & $(0, 3)$ & $(1, 3)$ & $(2, 3)$ & $\cdots$ \\
\midrule
\shortstack[l]{Emitted clean chunk\\($\sigma_4=0$)} & -- & -- & -- & $k=0$ & $k=1$ & $k=2$ & $\cdots$ \\
\bottomrule
\end{tabular}
\end{adjustbox}
\captionsetup{position=bottom}
\caption{Stage-by-round wavefront schedule across $S=4$ DiT GPUs ($g = s+1$). Each entry $(k, s)$ denotes chunk $k$ denoising $\sigma_s \to \sigma_{s+1}$ using chunk $k-1$'s locally buffered $f_h=3$ history tail. After the $4$-round fill ($r=0\dots 3$), GPU 4 emits one $2\text{s}$ chunk per round.}
\label{tab:supp_wavefront}
\end{table}

\paragraph{Wavefront vs.\ Ulysses Scaling Efficiency}
Extending the throughput comparison in \cref{tab:efficiency} of the main paper, \cref{tab:supp_ulysses} benchmarks our $4$-GPU wavefront scheduler directly against single-GPU execution and Ulysses sequence parallelism on $5\text{s}$ chunks at $768\text{p}$ ($1376\times 768$, $4$ denoising steps per chunk). Under an identical $4$-GPU DiT budget, Ulysses achieves $26.4\text{ FPS}$ ($1.14\text{ s}$ per forward pass), which is roughly $15\%$ slower than $4$-GPU wavefront ($31.0\text{ FPS}$), because Ulysses incurs repeated cross-GPU all-to-all attention communication at every transformer layer whereas wavefront passes only compact chunk latents between stages. Scaling Ulysses to $8$ GPUs raises isolated DiT throughput to $49.0\text{ FPS}$ ($\sim 1.6\times$ the $4$-GPU wavefront speed), yet saturates an entire $8$-GPU node. Because end-to-end streaming on a single machine must also budget GPUs for resident vLLM structured prompting, periodic keyframe anchor editing, and VAE encoding/decoding (\cref{tab:supp_gpus}), wavefront delivers higher per-GPU DiT efficiency and superior single-node generality than Ulysses under practical system budgets.

\begin{table}[!htbp]

\centering
\footnotesize
\setlength{\tabcolsep}{2pt}

\footnotesize
\setlength{\tabcolsep}{5.5pt}
\begin{adjustbox}{max width=\linewidth}
\begin{tabular}{lccc}
\toprule
Strategy & GPUs & Forward Time & Steady-State Speed \\
\midrule
Single GPU & 1 & $3.72\text{ s}$ & $8.1\text{ FPS}$ \\
Ulysses & 4 & $1.14\text{ s}$ & $26.4\text{ FPS}$ \\
Ulysses & 8 & $0.61\text{ s}$ & $49.0\text{ FPS}$ \\
\rowcolor{paperblue!10}
Wavefront (Ours) & 4 & $3.72\text{ s}$ & $31.0\text{ FPS}$ \\
\bottomrule
\end{tabular}
\end{adjustbox}
\captionsetup{position=bottom}
\caption{DiT parallelism comparison on $5\text{s}$ chunks at $768\text{p}$ ($1376\times 768$, $4$ denoising steps per chunk), extending the efficiency evaluation in \cref{tab:efficiency} of the main paper.}
\label{tab:supp_ulysses}
\end{table}

\paragraph{Chunk Duration and End-to-End Throughput Breakdown}
\cref{tab:supp_chunk_speed} compares isolated $4$-GPU DiT wavefront speed against full $8$-GPU end-to-end streaming throughput across chunk durations from $1\text{s}$ to $5\text{s}$. Beyond DiT denoising, the end-to-end measurement accounts for the full auxiliary pipeline: vLLM-served Gemma-4-31B-it image prompt annotation (GPU 5), reference-guided anchor refresh (GPU 6), text-encoder prompt encoding (GPU 7), and streaming VAE encoding/decoding (GPU 8). All speeds in \cref{tab:supp_chunk_speed} are benchmarked under a conservative per-chunk anchor refresh setting (refreshing the anchor on every single chunk). At $3\text{s}\text{--}5\text{s}$ chunks, auxiliary prompting and anchoring are largely hidden behind the DiT wavefront, sustaining $30.4\text{--}30.5\text{ FPS}$ end-to-end (nearly matching DiT-only speed), whereas shortening the chunk to $1\text{s}$ causes per-chunk anchoring and codec overhead to bottleneck throughput at $13.7\text{ FPS}$. In the main paper, we select $2\text{s}$ chunks ($27.3\text{ FPS}$ end-to-end, exceeding native $24\text{ FPS}$ real-time playback) to balance real-time speed with low-latency, responsive anchor updates; in practice, both the chunk duration and the anchor refresh frequency remain freely configurable according to latency and throughput requirements.

\begin{table}[!htbp]
\centering

\footnotesize
\setlength{\tabcolsep}{7.5pt}
\begin{adjustbox}{max width=\linewidth}
\begin{tabular}{lcc}
\toprule
Chunk Duration & DiT-Only (FPS) & End-to-End (FPS) \\
\midrule
$5\text{s}$ & $30.9$ & $30.5$ \\
$4\text{s}$ & $31.9$ & $30.5$ \\
$3\text{s}$ & $32.7$ & $30.4$ \\
\rowcolor{paperblue!10}
$2\text{s}$ (Default) & $32.4$ & $27.3$ \\
$1\text{s}$ & $27.8$ & $13.7$ \\
\bottomrule
\end{tabular}
\end{adjustbox}
\captionsetup{position=bottom}
\caption{DiT-only vs.\ end-to-end streaming throughput across chunk durations at $768\text{p}$ on the $8\times\text{H100}$ deployment, with anchor refresh enabled on every chunk.}
\label{tab:supp_chunk_speed}
\end{table}

\begin{figure*}[!tbp]

\centering
\includegraphics[width=\textwidth]{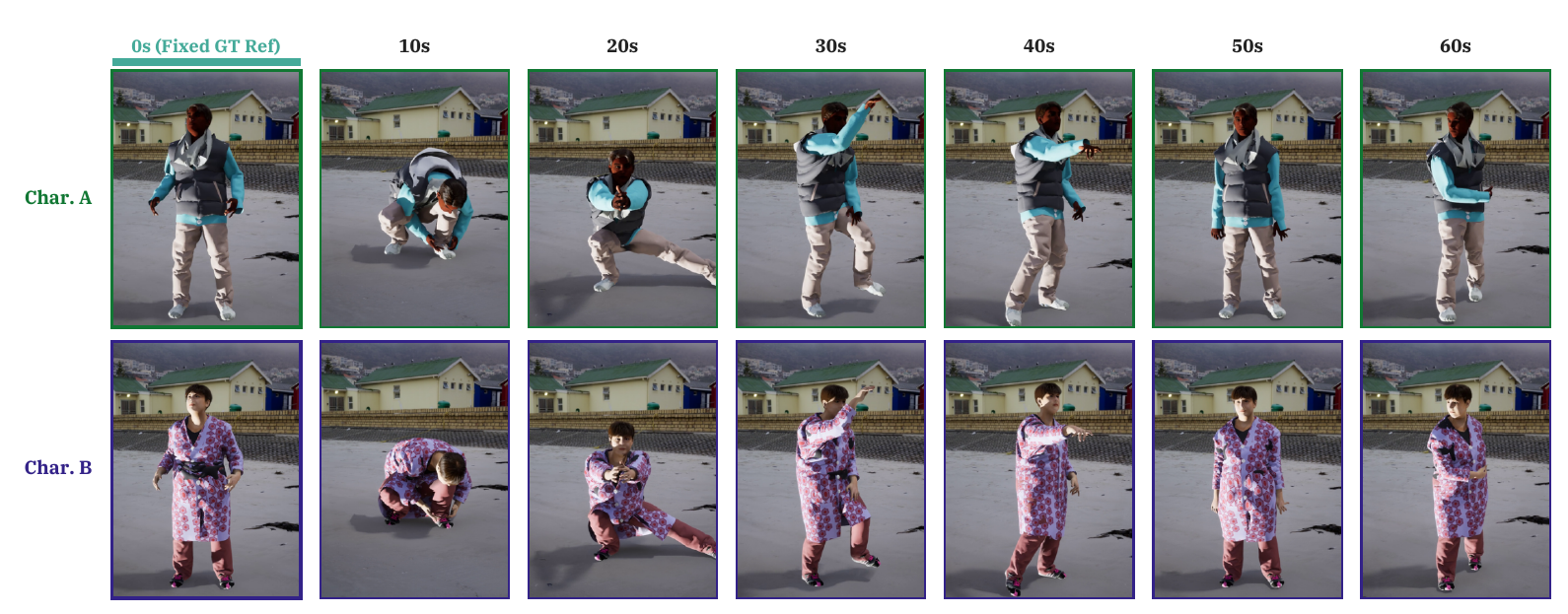}
\caption{One representative paired $60\text{s}$ sequence from our $20$-video BEDLAM2.0 quantitative benchmark (\cref{tab:main_quant}), sampled uniformly every $10\text{s}$ from $0\text{s}$ to $60\text{s}$. Character A (top) and Character B (bottom) share the exact same motion timeline, camera trajectory, HDRI environment, and three-point lighting while differing in body shape, hairstyle, and garments. For fair paired evaluation across all methods, every baseline and \paper fix the target ground-truth first frame ($0\text{s}$, highlighted) as the sole reference image without anchor refresh.}
\label{fig:supp_bedlam_bench}
\end{figure*}

\paragraph{Paired 60s BEDLAM2.0 Benchmark Construction}
To obtain pixel-aligned ground truth for minute-scale quantitative evaluation (\cref{tab:main_quant} in the main paper), we construct a benchmark of $20$ paired $60\text{s}$ continuous single-shot videos ($1{,}440$ frames at $24\text{ FPS}$, $704\times 1280$ portrait resolution) rendered from BEDLAM2.0~\cite{tesch2025bedlam2} assets; \cref{fig:supp_bedlam_bench} illustrates one representative pair from the test set. Each HDRI scene pairs two distinct identities (Character A and Character B) with non-overlapping body shapes, skin materials, skeletal hair bindings, clothing families, and footwear, applying foot-height adaptation to compensate for stature differences while locking the exact same motion timeline, camera trajectory (SHA-256 verified across each pair), HDRI panoramic environment, and three-point directional lighting (key, fill, and rim lights). To span a full $60\text{s}$ continuous shot without scene cuts, multiple non-overlapping source motion clips (never reused across scenes) are concatenated via $\sim 0.8\text{s}$ pose blending; garments are converted from official caches to skinned meshes to preserve appearance without per-shot cloth re-simulation. Automated pair verification confirms world-rotation error $< 10^{-4\circ}$ and background mean absolute difference $\le 0.011 / 255$ across paired renders, and all rendered scenes and identities remain strictly disjoint from our real-world training corpus. Because exact frame-level ground truth is available on this benchmark, to ensure strict fairness across all baselines, every evaluated method fixes the target ground-truth first frame ($t=0\text{s}$) as its reference image throughout the $60\text{s}$ rollout, and \paper likewise keeps this initial anchor fixed without periodic anchor refresh on this paired benchmark.

\paragraph{Deployment Allocation and Standardized Evaluation Protocols}
\cref{tab:supp_gpus} details our $8\times\text{H100 (80GB)}$ real-time deployment: asynchronous VLM captioning (GPU 5), reference-guided keyframe anchoring (GPU 6), text encoding (GPU 7), and streaming VAE codec (GPU 8) run alongside the $4$-GPU DiT wavefront (GPUs 1--4), emitting one $2\text{s}$ ($48$-frame) chunk every $1.76\text{s}$ after warmup ($34.2\text{ FPS}$ DiT, $27.3\text{ FPS}$ end-to-end RGB). In \cref{tab:efficiency} (768p, FlashAttention-3 eager mode), baselines run $8$-GPU Ulysses parallelism over $5\text{s}$ clips ($80$ frames at $16\text{ FPS}$ or $120$ at $24\text{ FPS}$) with pre-encoded references, prompts, source latents, and auxiliary poses/masks under both default steps and merged $4$-step LightX2V~\cite{lightx2v} LoRAs; \paper's $4.4\text{s}$ per $5\text{s}$ converts steady-state $27.3\text{ FPS}$ streaming throughput over $120$ frames.

\begin{table}[!htbp]

\centering
\footnotesize
\setlength{\tabcolsep}{2pt}

\begin{adjustbox}{max width=\linewidth}
\begin{tabularx}{\linewidth}{@{}l >{\raggedright\arraybackslash}p{0.30\linewidth} >{\raggedright\arraybackslash}X@{}}
\toprule
GPU ID & Assigned Role & Streaming Execution Details \\
\midrule
GPUs 1--4 & Synthesis DiT ($\times 4$) & Full $22\text{B}$ replicas (merged in BF16); GPU $s+1$ executes step $s \in \{0,1,2,3\}$ across chunks, retains the $3$-latent tail ($\sim 1\text{ MB}$) locally for the next round's history, and passes denoised chunk latents forward to emit one completed $2\text{s}$ chunk per round after pipeline fill. \\
GPU 5 & VLM Structured Prompting & Resident vLLM server running Gemma-4-31B-it (FP8) for target assignment, structured observation, and visibility-aware prompt rewriting. \\
GPU 6 & Reference-Guided Anchoring & Executes periodic $2\text{s}$ keyframe extraction and the $4$-step anchoring DiT, handing denoised anchor latents $\hat{\bm{z}}^{\text{anc}}$ directly to GPUs 1--4 without pixel decoding. \\
GPU 7 & Text Encoder & Encodes visibility-aware prompts produced by the VLM into text conditioning embeddings for both anchoring and synthesis. \\
GPU 8 & Streaming VAE Codec & Runs the streaming causal 3D conv-VAE encoder/decoder with audio muxing for continuous chunk I/O. \\
\bottomrule
\end{tabularx}
\end{adjustbox}
\captionsetup{position=bottom}
\caption{End-to-end process and GPU allocation on $8\times\text{NVIDIA H100 (80GB)}$ GPUs for real-time 768p streaming.}
\label{tab:supp_gpus}
\end{table}

On the $20$ paired $60\text{s}$ BEDLAM2.0~\cite{tesch2025bedlam2} sequences (strictly disjoint from all training sources and identities), open-source baselines scale to $60\text{s}$ via overlapping continuation ($3$ clean tail latents) under full CFG, while proprietary models generate two $30\text{s}$ segments conditioned additionally on the first segment's final frame. Frame alignment maps $24\text{ FPS}$ $1$-to-$1$ and $16\text{ FPS}$ frame $i$ to $\operatorname{round}(1.5i)$ without interpolation. Full-frame SSIM~\cite{wang2004ssim} uses an $11\times 11$ Gaussian window ($\sigma=1.5$), LPIPS~\cite{zhang2018lpips} uses the AlexNet backbone, Subject DINO~\cite{oquab2023dinov2} evaluates DINOv2-base CLS cosine similarity on square-padded $224\times 224$ ImageNet-normalized crops of $+10\%$ expanded SAM3~\cite{carion2025sam3} GT character boxes (skipping empty GT frames), background PSNR/SSIM evaluate against source frames exclusively outside the $41\text{ px}$-dilated SAM3~\cite{carion2025sam3} GT character mask (evaluating the full frame whenever no GT character is present), lip sync uses SyncNet~\cite{chung2016syncnet} (\texttt{syncnet\_python} on the longest continuous face track with muxed source audio, averaging Sync-C and Sync-D over non-silent, valid-confidence windows), and $E_{\text{seam}}$ (\cref{eq:seam_error}) measures the median boundary magnitude deviation on half-resolution \texttt{uint8} $[0, 255]$ floats over recorded chunk seams $\mathcal{B}$.

\end{document}